\documentclass[10pt,twocolumn,letterpaper]{article}
\usepackage[pagenumbers]{cvpr}
\usepackage{iftex}
\ifXeTeX
  \usepackage{fontspec}
\fi
\usepackage{booktabs}
\usepackage{multirow}
\usepackage{graphicx}
\usepackage{xcolor}
\usepackage{colortbl}
\definecolor{tabfirst}{HTML}{8EBADE}   %
\definecolor{tabsecond}{HTML}{BFD7EC}  %
\definecolor{tabthird}{HTML}{E4EEF8}   %
\usepackage{xspace}
\usepackage{tikz}
\usepackage{pifont}
\usepackage{pgfplots}
\pgfplotsset{compat=1.18}
\usetikzlibrary{arrows.meta,positioning,calc,fit,backgrounds,patterns,shadows}
\newcommand{\tfirst}{\cellcolor{tabfirst}}
\newcommand{\tsecond}{\cellcolor{tabsecond}}
\newcommand{\tthird}{\cellcolor{tabthird}}
\usepackage{array}
\newcolumntype{N}[1]{>{\centering\arraybackslash}p{#1}}
\newlength{\numcolw}
\newlength{\numcolwtmp}
\newcommand{\setnumcolw}[3]{%
  \settowidth{\numcolw}{#1}%
  \settowidth{\numcolwtmp}{#2}\ifdim\numcolwtmp>\numcolw\setlength{\numcolw}{\numcolwtmp}\fi
  \settowidth{\numcolwtmp}{#3}\ifdim\numcolwtmp>\numcolw\setlength{\numcolw}{\numcolwtmp}\fi
  \addtolength{\numcolw}{2pt}}%
\usepackage{blindtext}
\usepackage{afterpage} %
\newcommand{\method}{SpatialPaw\xspace}
\newcommand{\benchname}{PawPrints\xspace}
\newcommand{\pawicon}{\raisebox{-0.15\height}{\includegraphics[height=1em]{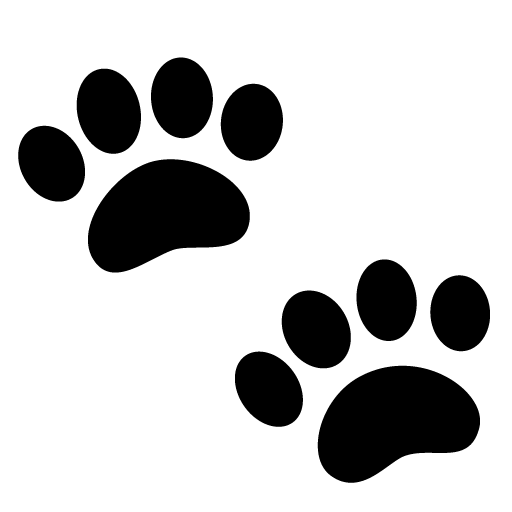}}}

\newif\ifsecondarydirection
\secondarydirectionfalse
\newcommand{\paragrapht}[1]{\noindent\textbf{#1}}

\definecolor{cvprblue}{HTML}{3F6FA6}
\usepackage[pagebackref,breaklinks,colorlinks,allcolors=cvprblue]{hyperref}
\hypersetup{pdftitle={SpatialPaw: Delegating Spatial Reasoning for Fast, Lightweight Training-Free Agents}, pdfauthor={Minkyeong Jeon, Seokju Cho, Eunju Yang, Donghwan Shin, Honggyu An, Seojeong Park, Wooseok Jang, Jaewoo Jung, Mungyeom Kim, Min-Hung Chen, Hyunjung Shim, Seungryong Kim}}
\def\confName{CVPR}
\def\confYear{2027}

\title{\texorpdfstring{SpatialPaw\,\pawicon}{SpatialPaw}: Delegating Spatial Reasoning for Fast, Lightweight Training-Free Agents}
\author{
Minkyeong Jeon$^{1}$ \quad
Seokju Cho$^{1}$ \quad
Eunju Yang$^{1}$ \quad
Donghwan Shin$^{1}$ \\
Honggyu An$^{1}$ \quad
Seojeong Park$^{1}$ \quad
Wooseok Jang$^{1}$ \quad
Jaewoo Jung$^{1}$ \\
Mungyeom Kim$^{1}$ \quad
Min-Hung Chen$^{2}$ \quad
Hyunjung Shim$^{1\dagger}$ \quad
Seungryong Kim$^{1\dagger}$ \\[4pt]
$^{1}$KAIST \qquad $^{2}$NVIDIA \\[2pt]
{\small $^{\dagger}$Co-corresponding authors} \\[3pt]
{\small \url{https://cvlab-kaist.github.io/SpatialPaw/}}
}

\begin{document}
\twocolumn[{%
\renewcommand\twocolumn[1][]{#1}%
\maketitle
}]
\begin{abstract}
Multi-step spatial agents achieve strong 3D/4D reasoning by planning and writing tool-calling code across turns, yet this iterative loop incurs heavy multi-turn decoding and tool latency even on large models, and struggles on lightweight vision-language models (VLMs) due to unrecovered code errors, repeated perception calls, and misread visual outputs.
We propose \textbf{\method}, a training-free agentic framework that delegates 3D spatial computation from the VLM to external modules, replacing multi-turn code generation with direct answering from compact text.
Given a question, the VLM selects the relevant objects, keyframes, and viewpoint, whose 3D positions and motion are then computed and summarized in a compact text graph.
The VLM prefills the video, question, and text graph only once and reuses the resulting KV cache to generate multiple answers in parallel for majority voting, substantially reducing redundant computation and inference latency.
Without any training, \method generalizes across model families and backbones from 0.8B to 125B. With a 4B backbone, it ranks first across seven benchmarks, outperforming spatially fine-tuned models and training-based agents while running 2.7$\times$--7.1$\times$ faster than training-free agents, and at 125B it achieves accuracy competitive with recent multi-step agents while running up to 10.6$\times$ faster.
\end{abstract}

\section{Introduction}
\label{sec:intro}

\begin{figure}[t]
    \centering
    \includegraphics[width=\linewidth]{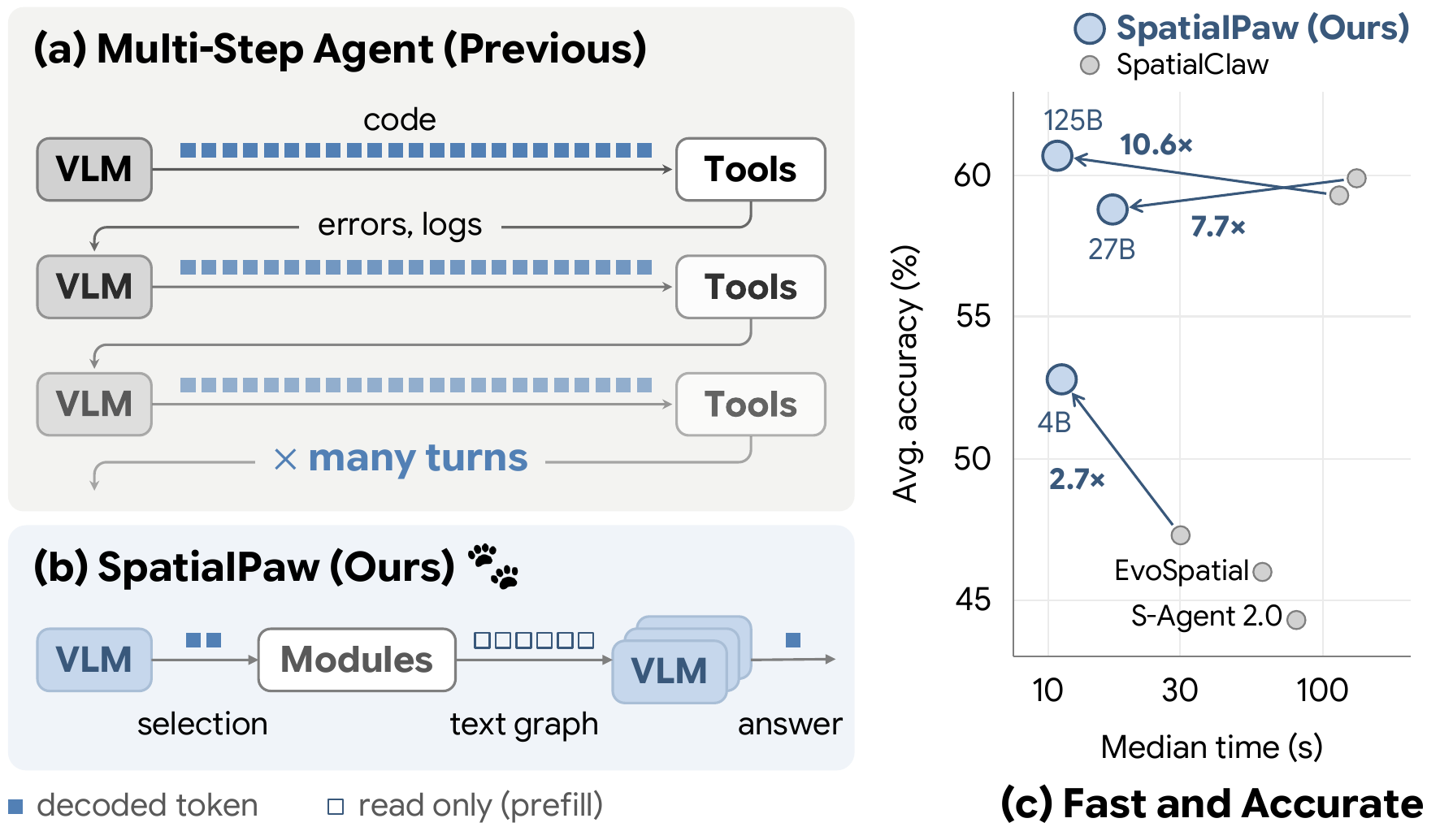}
    \caption{
        \textbf{Multi-step agents vs.\ \method.}
        (a) Existing spatial agents~\cite{cho2026spatialclaw} repeatedly decode tool-calling code and revise it from execution feedback across turns.
        (b) \method restricts the VLM to a short selection while external modules build a compact text graph in one pass, which the VLM reads in a shared prefill to answer by parallel majority voting.
        (c) Average accuracy across seven benchmarks versus median time per question. Each arrow goes from SpatialClaw~\cite{cho2026spatialclaw} to \method with the same backbone (4B, 27B, and 125B) and is labeled with the reduction in time.
    }
    \label{fig:comparison}
\end{figure}

Spatial reasoning about static and dynamic 3D scenes requires understanding where objects are and how both the objects and the camera move over time.
Recent work addresses this challenge with multi-step agents, in which a vision-language model (VLM) plans a procedure, writes code to invoke perception tools, and refines its actions from execution feedback~\cite{cho2026spatialclaw,gong2026sagent20spatialreasoning,yu2026evospatialexperiencedrivenskilltool,guo2026pursuing} (Figure~\ref{fig:comparison}a).
While effective on capable backbones, this iterative loop generates reasoning and code sequentially across many turns, incurring substantial decoding and tool-execution latency.

This overhead becomes even more acute in embodied applications such as wearable assistants~\cite{horton2026r3dquantitative3dspatial, huang2024vincirealtimeembodiedsmart} and mobile robots~\cite{Song_2025_CVPR, shi2025hribenchbenchmarkingvisionlanguagemodels}.
Operating under tight memory, compute, and power budgets makes repeatedly querying a large remote model across turns slow and costly, calling for lightweight agentic pipelines that remain fast on large models while also enabling small VLMs to perform spatial reasoning locally.

\definecolor{mvslate}{HTML}{D1D1D1}
\definecolor{mvslatedark}{HTML}{7F7F7F}
\definecolor{mvtan}{HTML}{A9BED6}
\definecolor{mvbrown}{HTML}{39587B}
\definecolor{mvgray}{HTML}{D1D1D1}
\definecolor{mvgraydark}{HTML}{7F7F7F}
\definecolor{mvterra}{HTML}{5280B5}
\definecolor{mvterralight}{HTML}{B9CCE3}
\definecolor{mvcream}{HTML}{A9BED6}
\definecolor{mvgrid}{HTML}{E8E8E8}
\definecolor{mvink}{HTML}{7F7F7F}
\pgfplotsset{
  mvaxis/.style={
    ybar=2pt, height=3.7cm, ymin=0,
    axis x line*=bottom, axis y line*=left,
    axis line style={mvink, line width=0.3pt},
    ymajorgrids, grid style={mvgrid, line width=0.3pt},
    tick style={draw=none},
    tick label style={font=\scriptsize, text=black},
    label style={font=\scriptsize, text=black},
    ylabel near ticks, ylabel shift=-3pt, ylabel style={font=\scriptsize, text=black},
    x tick label style={font=\scriptsize, align=center, text=black},
    nodes near coords, nodes near coords style={font=\tiny, scale=0.8, text=black, inner sep=1.5pt},
    legend style={draw=none, fill=none, font=\scriptsize, legend columns=2, at={(0.5,1.04)}, anchor=south,
                  /tikz/every even column/.append style={column sep=6pt}},
    legend image code/.code={\draw[#1, draw=none] (0cm,-0.08cm) rectangle (0.22cm,0.12cm);},
    every axis plot/.append style={draw=none},
  },
}
\newcommand{\mvtitle}[2]{\textbf{(#1)} \textbf{#2}}
\newcommand{\mvsub}[1]{{\tiny #1\vphantom{1g}}}
\providecommand{\mvsep}{\raisebox{-0.42cm}[0pt][0pt]{\makebox[0pt]{\tikz{\draw[black!25, line width=0.4pt, dash pattern=on 2pt off 2pt] (0,0) -- (0,3.85cm);}}}}
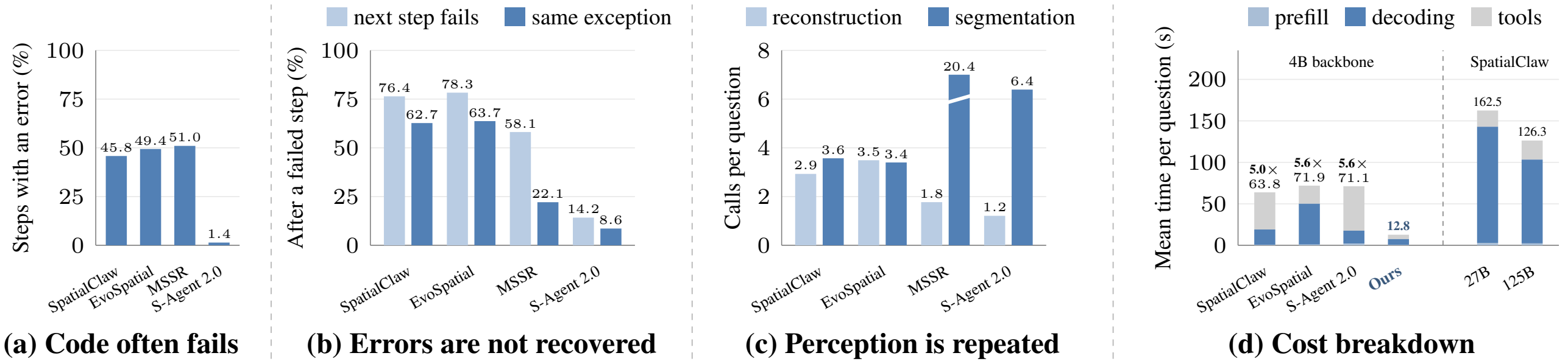
\begin{figure*}[t]
\centering
\begin{minipage}[t]{0.18\linewidth}
  \centering
  \begin{tikzpicture}
  \begin{axis}[mvaxis, width=\linewidth, ymax=100, ytick={0,25,50,75,100},
      ylabel={Steps with an error (\%)}, bar width=6.5pt, enlarge x limits=0.2,
      symbolic x coords={sc,evo,mssr,sa}, xtick=data,
      xticklabels={{SpatialClaw},{EvoSpatial},{MSSR},{S-Agent 2.0}},
      x tick label style={font=\tiny, text=black, rotate=30, anchor=north east, inner sep=1pt},
      nodes near coords={\pgfmathprintnumber[fixed,fixed zerofill,precision=1]{\pgfplotspointmeta}}]
    \addplot[fill=mvterra] coordinates {(sc,45.8) (evo,49.4) (mssr,51.0) (sa,1.4)};
    \node[anchor=south, font=\scriptsize, inner sep=3pt] at (axis description cs:0.5,1.04) {\vphantom{steps}};
  \end{axis}
  \end{tikzpicture}\\[-2pt]
  {\small \mvtitle{a}{Code often fails}}
\end{minipage}\hfill\mvsep\hfill
\begin{minipage}[t]{0.255\linewidth}
  \centering
  \begin{tikzpicture}
  \begin{axis}[mvaxis, width=\linewidth, ymax=100, ytick={0,25,50,75,100},
      ylabel={After a failed step (\%)}, bar width=6.5pt, enlarge x limits=0.2,
      symbolic x coords={sc,evo,mssr,sa}, xtick=data,
      xticklabels={{SpatialClaw},{EvoSpatial},{MSSR},{S-Agent 2.0}},
      x tick label style={font=\tiny, text=black, rotate=30, anchor=north east, inner sep=1pt},
      nodes near coords={\pgfmathprintnumber[fixed,fixed zerofill,precision=1]{\pgfplotspointmeta}}]
    \addplot[fill=mvterralight]   coordinates {(sc,76.4) (evo,78.3) (mssr,58.1) (sa,14.2)};
    \addplot[fill=mvterra] coordinates {(sc,62.7) (evo,63.7) (mssr,22.1) (sa,8.6)};
    \legend{next step fails, same exception}
  \end{axis}
  \end{tikzpicture}\\[-2pt]
  {\small \mvtitle{b}{Errors are not recovered}}
\end{minipage}\hfill\mvsep\hfill
\begin{minipage}[t]{0.255\linewidth}
  \centering
  \begin{tikzpicture}
  \begin{axis}[mvaxis, width=\linewidth, ymax=8, ytick={0,2,4,6,8},
      ylabel={Calls per question}, bar width=6.5pt, enlarge x limits=0.2,
      symbolic x coords={sc,evo,mssr,sa}, xtick=data,
      xticklabels={{SpatialClaw},{EvoSpatial},{MSSR},{S-Agent 2.0}},
      x tick label style={font=\tiny, text=black, rotate=30, anchor=north east, inner sep=1pt},
      nodes near coords={\pgfmathprintnumber[fixed,fixed zerofill,precision=1]{\pgfplotspointmeta}}]
    \addplot[fill=mvterralight] coordinates {(sc,2.93) (evo,3.49) (mssr,1.77) (sa,1.21)};
    \addplot[fill=mvterra, point meta=explicit] coordinates {(sc,3.57)[3.57] (evo,3.40)[3.40] (mssr,7.0)[20.4] (sa,6.39)[6.39]};
    \draw[white, line width=1.1pt] ([xshift=-0.6pt, yshift=-1.4pt]axis cs:mssr,6.0) -- ([xshift=9.1pt, yshift=1.4pt]axis cs:mssr,6.0);
    \legend{reconstruction, segmentation}
  \end{axis}
  \end{tikzpicture}\\[-2pt]
  {\small \mvtitle{c}{Perception is repeated}}
\end{minipage}\hfill\mvsep\hfill
\begin{minipage}[t]{0.29\linewidth}
  \centering
  \begin{tikzpicture}
  \begin{axis}[mvaxis, ybar stacked, width=\linewidth, ymax=235, ytick={0,50,100,150,200},
      ylabel={Mean time per question (s)}, bar width=6.5pt, enlarge x limits=0.1,
      symbolic x coords={sc,evo,sa,ours,sep,sc27,sc125}, xtick={sc,evo,sa,ours,sc27,sc125},
      xticklabels={{SpatialClaw},{EvoSpatial},{S-Agent 2.0},{\textcolor{mvbrown}{\textbf{Ours}}},{27B},{125B}},
      x tick label style={font=\tiny, text=black, rotate=30, anchor=north east, inner sep=1pt},
      nodes near coords={},
      legend style={legend columns=3, /tikz/every even column/.append style={column sep=3pt}},
      legend image code/.code={\draw[#1, draw=none] (0cm,-0.08cm) rectangle (0.22cm,0.12cm);}]
    \addplot[fill=mvcream, bar shift=0pt]   coordinates {(sc,0.65) (evo,0.89) (sa,2.04) (ours,0.53) (sc27,2.90) (sc125,2.29)};
    \addplot[fill=mvterra, bar shift=0pt] coordinates {(sc,18.4) (evo,49.2) (sa,15.6) (ours,6.9) (sc27,140.0) (sc125,101.0)};
    \addplot[fill=mvslate, bar shift=0pt] coordinates {(sc,44.8) (evo,21.8) (sa,53.5) (ours,5.3) (sc27,19.6) (sc125,23.0)};
    \legend{prefill, decoding, tools}
    \draw[mvink, line width=0.3pt, dash pattern=on 1.5pt off 1.5pt] (axis cs:sep,0) -- (axis cs:sep,235);
    \node[font=\tiny, anchor=north, inner sep=1.5pt, text=black] at ($(axis cs:evo,235)!0.5!(axis cs:sa,235)$) {4B backbone};
    \node[font=\tiny, anchor=north, inner sep=1.5pt, text=black] at ($(axis cs:sc27,235)!0.5!(axis cs:sc125,235)$) {SpatialClaw};
    \node[font=\tiny, scale=0.8, above, inner sep=1.5pt, align=center] at (axis cs:sc27,162.5) {162.5};
    \node[font=\tiny, scale=0.8, above, inner sep=1.5pt, align=center] at (axis cs:sc125,126.3) {126.3};
    \node[font=\tiny, scale=0.8, above, inner sep=1.5pt, align=center] at (axis cs:sc,63.85) {\textbf{5.0$\times$}\\[-0.5pt]\pgfmathprintnumber[fixed,fixed zerofill,precision=1]{63.8}};
    \node[font=\tiny, scale=0.8, above, inner sep=1.5pt, align=center] at (axis cs:evo,71.89) {\textbf{5.6$\times$}\\[-0.5pt]\pgfmathprintnumber[fixed,fixed zerofill,precision=1]{71.9}};
    \node[font=\tiny, scale=0.8, above, inner sep=1.5pt, text=mvbrown] at (axis cs:ours,12.73) {\textbf{12.8}};
    \node[font=\tiny, scale=0.8, above, inner sep=1.5pt, align=center] at (axis cs:sa,71.14) {\textbf{5.6$\times$}\\[-0.5pt]\pgfmathprintnumber[fixed,fixed zerofill,precision=1]{71.1}};
  \end{axis}
  \end{tikzpicture}\\[-2pt]
  {\small \mvtitle{d}{Cost breakdown}}
\end{minipage}
\caption{
\textbf{Analysis of existing agent pipelines.}
All agents use Qwen3.5-4B and are run on the same 700 questions, 100 from each of the 7 benchmarks in Table~\ref{tab:relwork_comparison}, except for the 27B and 125B bars in (d).
(a) Share of executed steps that raise an error.
(b) Share of failed steps that are followed by another failure, and by the same exception.
(c) Number of 3D reconstruction and segmentation calls within a single question; the MSSR segmentation bar is truncated.
(d) Mean time per question, divided into prefill, decoding, and the time outside the VLM (tools). Left of the dashed line, all agents use the 4B backbone. Right of it, SpatialClaw~\cite{cho2026spatialclaw} uses Qwen3.8-27B and Qwen3.8-Flash-Next (125B). The bold factors are relative to \method.
}
\label{fig:motivation}
\end{figure*}

Existing spatial agents, however, face limitations across model scales (Figure~\ref{fig:motivation}).
On small backbones, the agentic loop tends to become unreliable.
When we evaluate representative spatial agents on a 4B VLM, nearly half of the executed steps fail with an error, and error feedback rarely leads to recovery, as failed steps are usually followed by further failures and often by the same exception.
Invoking tools inside step-by-step code can additionally cause agents to run expensive 3D reconstruction and segmentation multiple times within a single question.
On larger backbones, code generation appears to be more reliable, whereas the cost of the loop remains substantial.
Each question still requires repeated turns of planning, coding, and revision, and in our measurements sequential decoding across these turns accounts for most of the time per question.
These observations suggest that the main limitation shifts from reliability on small models toward latency on larger ones.

We propose \textbf{\method}, a training-free agentic framework that delegates 3D spatial computation from the VLM to deterministic vision modules, replacing multi-turn code generation with direct answering from compact text (Figure~\ref{fig:comparison}b).
Given a video and a question, the VLM first outputs only a short structured selection identifying the queried objects, their visible keyframes, and the reference viewpoint.
Vision foundation models and deterministic geometry routines then reconstruct the scene once, track the selected objects in a single pass, and compute their 3D positions, distances, bearings, and motion in the chosen viewpoint's coordinate frame, compiling them into a filtered, compact \emph{text graph}.
Finally, the same VLM reads the video, the question, and the text graph to answer directly without generating code, avoiding execution errors on small backbones while allowing larger backbones to dedicate their capacity to visual grounding and spatial reasoning without multi-turn decoding overhead.
Because all sampled answers share a single input prompt, encoding it once enables parallel generation of short responses for majority voting with small latency overhead.

Without any task-specific training, \method transfers directly across model families and operates across backbones from 0.8B to 125B parameters.
With a 4B backbone, \method achieves 52.8\% average accuracy across seven spatio-temporal and spatial reasoning benchmarks, improving over its base model by 10.2 points, ranking first on every benchmark, and outperforming spatially fine-tuned expert models and training-based agents while running 2.7$\times$ to 7.1$\times$ faster in median latency than training-free agents.
At smaller scales, our 2B pipeline matches the 4B base model, while at larger scales \method improves over the 125B base model by 10.5 points and surpasses SpatialClaw~\cite{cho2026spatialclaw} in average accuracy at up to 10.6$\times$ lower latency.
We also introduce \textbf{\benchname}, a benchmark of 560 questions on camera and object motion disentanglement, trajectory perception, and novel-view reasoning.

Our main contributions are as follows:
\begin{enumerate}
\item We analyze multi-step spatial agents across model scales and find that small VLMs suffer from unrecovered execution errors and repeated perception, whereas on larger VLMs multi-turn decoding accounts for most of the latency.
\item We propose \method, a training-free framework that delegates 3D spatial computation to external modules. The VLM selects what a question concerns and answers from a compact text graph that is prefilled once for compact parallel answer decoding.
\item At 4B, \method ranks first across seven benchmarks without any training, outperforming spatially fine-tuned models and running 2.7$\times$--7.1$\times$ faster than training-free agents on the same backbone.
It also scales across model sizes from 0.8B to 125B, matching or surpassing SpatialClaw with up to 10.6$\times$ lower latency.
\end{enumerate}

\section{Related Work}
\label{sec:related}

\begin{figure*}[t]
    \centering
    \includegraphics[width=\linewidth]{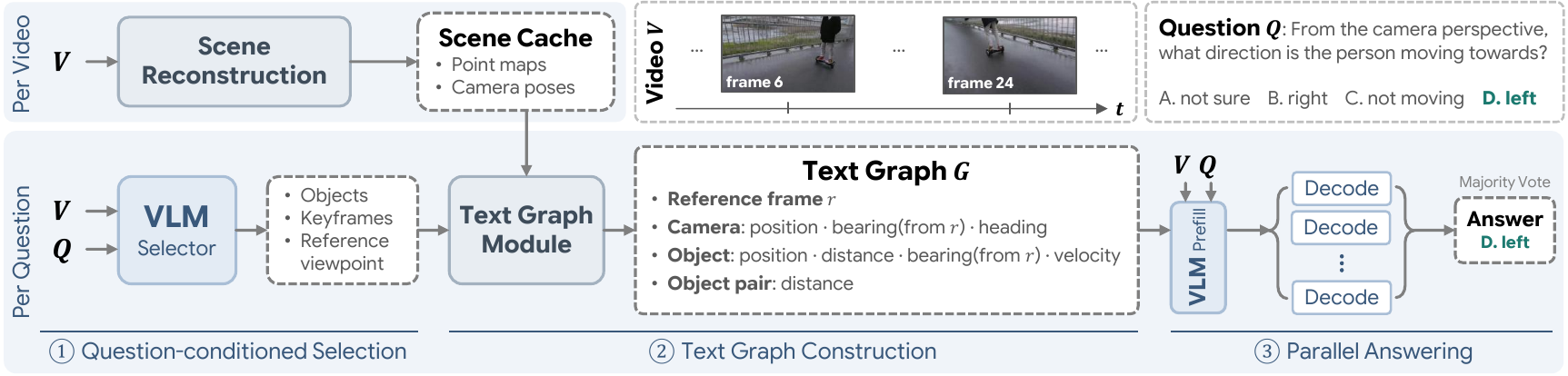}
    \caption{
        \textbf{Overview of \method.}
        Given a video and a question, (1) the VLM selects the queried objects, keyframes, and reference viewpoint,
        (2) vision foundation models and geometry routines reconstruct the scene, track the selected objects, and compile compact viewpoint-centered text evidence, and
        (3) the same model reads the evidence together with the video and the question in parallel to decide the final answer by majority vote.
    }
    \label{fig:framework_overview}
\end{figure*}

\paragrapht{Spatial representations for VLMs.}
Prior work augments VLMs with intermediate representations, including reconstructed 3D features~\cite{fan2026vlm3r}, visual prompts~\cite{li2025seetrek}, or textual representations such as cognitive maps~\cite{huang2026video2layoutrecallreconstructmetricgrounded,wang2025mindcube}, scene graphs~\cite{milivojevic2026graphwrit3r}, explicit 3D representations~\cite{ma2025spatialreasonerexplicitgeneralizable3d}, and spatio-temporal relations~\cite{wang2025videostrreinforcingmllmsvideo}.
For dynamic scenes, recent methods fine-tune VLMs on 4D state chains of thought~\cite{yin2026mllmd,trace4d2026}, 4D imagery~\cite{chen20264dthinkerthinking4dimagery}, or region-level 4D features~\cite{yang20264d}.
Training-free methods instead inject evidence from vision foundation models into a frozen VLM, re-expressing objects in a question-defined frame for static images~\cite{Lee2025PerspectiveAwareRI, Wang2026AllocentricPD} or building 4D scene graphs and serialized object traces for dynamic scenes~\cite{Sohn2025SNOWSS}.
In contrast, \method{} brings question-defined viewpoints to dynamic scenes, letting the VLM select the queried objects, their keyframes, and the reference viewpoint, and expressing the object's trajectories in that viewpoint's frame as a compact text graph.

\paragrapht{Tool-using agents for spatial reasoning.}
Building on visual programming~\cite{Suris2023ViperGPTVI, Gupta2022VisualPC}, recent spatial agents invoke geometric modules through coding interfaces or structured actions~\cite{dai2026sagentspatialtooluseelicits, gong2026sagent20spatialreasoning, cho2026spatialclaw}, evolve tool skills and spatial memory~\cite{yu2026evospatialexperiencedrivenskilltool,openvlharness2026, li2026skill3devolvingsceneawareskills, zhou2026spatialbrainspatialintelligencegrowing}, reason with allocentric toolkits~\cite{ruan2026world2mindcognitiontoolkitallocentric}, or learn tool calls via SFT and RL~\cite{zhang2026think3dthinkingspacespatial, Chen_2026_CVPR}.
Following evidence that executable code outperforms JSON or text actions for LLM agents~\cite{Wang2024ExecutableCA}, SpatialClaw~\cite{cho2026spatialclaw} adopts code as the action interface. On small backbones, however, free-form code leads to unrecovered errors, while multi-turn loops repeat perception and prolong decoding (Section~\ref{sec:analysis}). To reduce this cost, MSSR~\cite{guo2026pursuing} prunes perception outputs toward a minimal sufficient set and PEPS~\cite{liu2026parseexecuteefficientspatial} parses queries into executable requirements to reduce
refinement rounds, while others distill agent traces or privileged 3D cues into a single model~\cite{Li2026SpatialOPSDSS,Li2026DistillingR3}, at the cost of additional training. \method{} instead reduces the VLM's action to a single structured selection and delegates the spatial computation to deterministic modules, whose result is read in one shared prefill without any training.

\section{Motivation}
\label{sec:analysis}

Agentic spatial reasoners assume that the backbone can plan a multi-step procedure, write code to invoke perception tools, and revise its actions from feedback.
We characterize the reliability and the computational cost of this loop, first on a small backbone, where its limitations are most pronounced, and subsequently on larger backbones.
Specifically, we evaluate four existing spatial agents, SpatialClaw~\cite{cho2026spatialclaw}, EvoSpatial~\cite{yu2026evospatialexperiencedrivenskilltool}, MSSR~\cite{guo2026pursuing}, and S-Agent2~\cite{gong2026sagent20spatialreasoning}, with Qwen3.5-4B~\cite{qwen35blog} as the backbone (Figure~\ref{fig:motivation}).

\paragrapht{Code often fails and errors are not recovered.}
With a 4B backbone, nearly half of the steps in code-generating agents raise an error (Figure~\ref{fig:motivation}a).
Agents that write an explicit plan also often deviate from it, and when a step fails, the next step usually fails as well, often with the same exception (Figure~\ref{fig:motivation}b).

\paragrapht{Perception is repeated and the loop is costly.}
Because tools are invoked inside step-by-step code, agents repeatedly run expensive 3D reconstruction and segmentation within a single question rather than executing each pass once (Figure~\ref{fig:motivation}c).
Combined with multi-turn decoding for planning, code generation, and failed retries, the loop spends tens of seconds on decoding and redundant tool execution, whereas prefill takes at most about two seconds (Figure~\ref{fig:motivation}d).

\paragrapht{Larger backbones amplify the cost of the loop.}
Larger backbones generate more reliable code, yet the multi-turn loop becomes more expensive because decoding accounts for a much larger share of the time per question on larger backbones.
With the 4B backbone, SpatialClaw spends most of its time on tool execution, whereas with the 27B and 125B backbones~\cite{qwen38} decoding takes up most of the time per question (Figure~\ref{fig:motivation}d).
Meanwhile, the geometric operations needed for spatial reasoning are deterministic and need not be synthesized per question.

\definecolor{tgobj}{HTML}{F6F0D5}
\definecolor{tgkey}{HTML}{BFD7EC}
\definecolor{tgview}{HTML}{D5F6E3}

\DeclareRobustCommand{\tghlc}[2]{%
  {\setlength{\fboxsep}{0.5pt}\colorbox{#1}{#2}}%
}

\begin{figure*}[t]
    \centering
    \includegraphics[width=\linewidth]{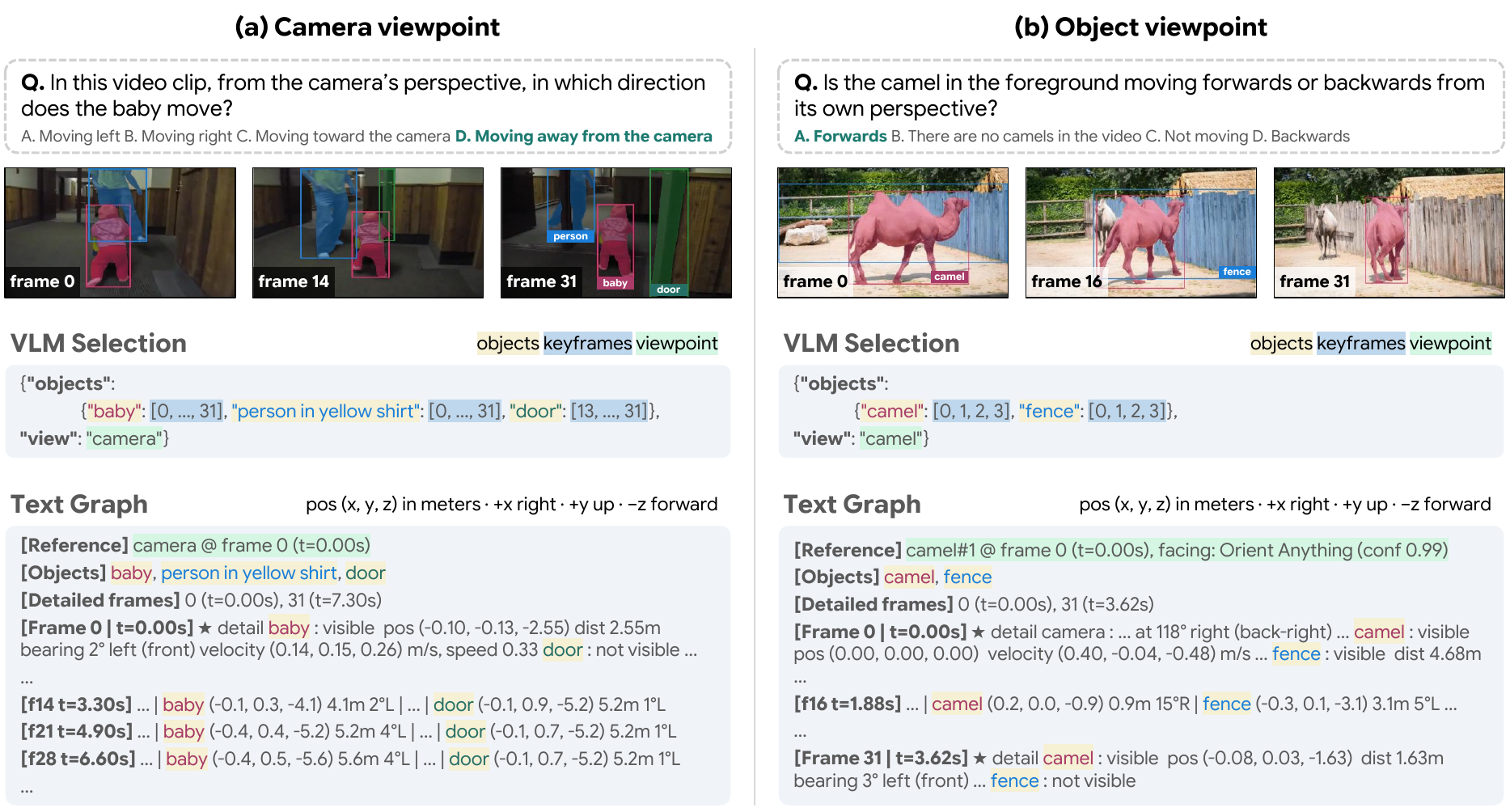}
    \caption{
        \textbf{Example selections and the resulting text graphs.}
        The VLM selects the \tghlc{tgobj}{objects}, their \tghlc{tgkey}{keyframes}, and the reference \tghlc{tgview}{viewpoint}.
        The text graph then describes the objects in the coordinate frame of that viewpoint, so that the answer can be read directly from the text.
    }
    \label{fig:textgraph}
\end{figure*}

\paragrapht{Spatial computation can be delegated for both small and large VLMs.}
These observations motivate a division of labor that is independent of model size.
The VLM handles only visual grounding and final answering, while dedicated modules perform the intermediate spatial computation in a single pass.
For small backbones, this design eliminates the code generation that such models cannot perform reliably, whereas with larger backbones, it eliminates the multi-turn decoding that dominates inference latency.

\section{Method}

\label{sec:method}

Given an input video $V$ and a question $Q$, \method proceeds in three stages, invoking the VLM only for initial grounding and final answering (Figure~\ref{fig:framework_overview}).
First, the VLM grounds the query by selecting the relevant objects $\mathcal{O}$, their visible keyframes, and the reference viewpoint $r$ (Section~\ref{sec:selection}).
Next, a deterministic perception pipeline reconstructs the scene once, tracks $\mathcal{O}$ in a single pass, and compiles their viewpoint-centered 3D trajectories into a compact \emph{text graph} $G$ (Section~\ref{sec:text_graph}; Figure~\ref{fig:textgraph}).
Finally, the same VLM reads $V$, $Q$, and $G$ in a shared prefill to sample $n$ parallel answers and aggregates them via majority voting (Section~\ref{sec:voting}).

\subsection{Question-Conditioned Selection}
\label{sec:selection}
Encoding every object across an entire scene yields lengthy descriptions dominated by task-irrelevant detail, whereas authoring a custom multi-step execution plan for each query is slow on large models and error-prone on small ones.
We therefore restrict the VLM's planning role to lightweight visual grounding, which VLMs perform reliably in a single short call.

Given uniformly sampled, indexed video frames and the question $Q$, the VLM outputs a concise structured specification of the queried physical objects $\mathcal{O}$ and the reference viewpoint $r$.
Each object in $\mathcal{O}$ is specified by a short noun phrase and the keyframes in which it is clearly visible ($\mathcal{O} = \varnothing$ for camera-only queries), while $r$ is chosen as either the camera or one of the objects in $\mathcal{O}$ when the question adopts an allocentric perspective.
At this stage, the VLM neither estimates geometric quantities nor predicts an answer, keeping output generation to a few tokens.

\subsection{Text Graph Construction}
\label{sec:text_graph}
Given $V$ and the selection $(\mathcal{O}, r)$, a deterministic perception pipeline synthesizes the text graph $G$.
Because this stage involves no agent for code generation, it avoids code-execution errors and follows a fixed sequence of operations.

\paragrapht{Single-pass 3D lifting and tracking.}
We estimate per-frame metric depth $D^t$, camera intrinsics $\mathbf{K}^t$, camera-to-world pose $\mathbf{T}^t$, and confidence maps $C^t$ in a single pass using Depth Anything~3~\cite{lin2026depth}.
Each pixel $\mathbf{x}$ in frame $t$ (with homogeneous coordinates $\bar{\mathbf{x}}$) is back-projected into the gravity-aligned world frame as:
\begin{equation}
\label{eq:backproject}
\mathbf{P}^t(\mathbf{x}) = \mathbf{T}^t \bigl( D^t(\mathbf{x})\, (\mathbf{K}^t)^{-1}\, \bar{\mathbf{x}} \bigr).
\end{equation}
In parallel, SAM~3.1~\cite{carion2026sam} detects each queried object $i \in \mathcal{O}$ within its selected keyframes from its noun phrase, initializes a track from the highest-scoring detection so that tracking begins from an unoccluded view, and propagates all object masks $\{M_i^t\}$ across the video in a single pass.
To suppress depth outliers and boundary bleed, the 3D position of object $i$ at frame $t$ is estimated as the coordinate-wise median over confident reconstructed points within its mask:
\begin{equation}
\label{eq:position}
\mathbf{p}_i^t = \operatorname{median}\bigl\{\, \mathbf{P}^t(\mathbf{x}) \;:\; \mathbf{x} \in M_i^t,\; C^t(\mathbf{x}) \ge \gamma \,\bigr\},
\end{equation}
where $\gamma$ denotes the reconstruction confidence threshold.

\paragrapht{Viewpoint-centered coordinate transformation.}
Spatial queries frequently reason from the perspective of an object or a specific timestamp rather than the instantaneous camera frame, requiring 3D coordinate transformations that VLMs struggle to perform implicitly.
We offload this geometric reasoning by expressing all trajectories in a static coordinate frame $(\mathbf{o}_r, \mathbf{R}_r)$ anchored to the selected reference viewpoint $r$ at its selected frame $k$.
Let $\mathbf{c}^t$ and $\mathbf{R}^t$ denote the camera center and the rotation of $\mathbf{T}^t$, and let $\mathbf{u}$ be the up direction given by scene gravity.
The origin $\mathbf{o}_r$ is the camera center $\mathbf{c}^k$ when $r$ is the camera and the object position $\mathbf{p}_r^k$ when $r$ is an object.
The axes are built from the direction $\mathbf{d}$ in which $r$ faces, projected onto the horizontal plane,
\begin{equation}
\label{eq:axes}
\mathbf{f} = \frac{\mathbf{d} - (\mathbf{d}^\top \mathbf{u})\,\mathbf{u}}{\lVert \mathbf{d} - (\mathbf{d}^\top \mathbf{u})\,\mathbf{u} \rVert}, \quad
\mathbf{e} = \mathbf{f} \times \mathbf{u}, \quad
\mathbf{R}_r = \bigl[\, \mathbf{e} \;\; \mathbf{u} \;\; {-\mathbf{f}} \,\bigr]^\top ,
\end{equation}
so that the axes point to the right of, above, and behind $r$ regardless of its tilt.
For the camera, $\mathbf{d}$ is its optical axis at frame $k$.
For an object, Orient Anything~\cite{pmlr-v267-wang25er} predicts an azimuth $\alpha$ and a polar angle $\beta$ of the object relative to the camera, which give:
\begin{equation}
\label{eq:facing}
\mathbf{d} = \mathbf{R}^k \bigl( -\sin\alpha,\; -\sin\beta\cos\alpha,\; -\cos\beta\cos\alpha \bigr)^\top .
\end{equation}
Each world position $\mathbf{p}_i^t$ (and analogously the camera center) is then mapped to the reference frame via
\begin{equation}
\label{eq:transform}
\tilde{\mathbf{p}}_i^t = \mathbf{R}_r \bigl( \mathbf{p}_i^t - \mathbf{o}_r \bigr).
\end{equation}
From these transformed trajectories, $G$ records per-frame camera pose and heading alongside each object's visibility, 3D coordinates $\tilde{\mathbf{p}}_i^t$, distance, bearing (expressed as both an azimuth angle and a discretized direction word), velocity, and pairwise inter-object distances.
With $\tilde{\mathbf{p}} = (\tilde{x}, \tilde{y}, \tilde{z})$ and $\tau^t$ the time of frame $t$, the distance, bearing, and velocity of an object and the distance between two objects are
\begin{equation}
\label{eq:quantities}
\begin{aligned}
d_i^t &= \lVert \tilde{\mathbf{p}}_i^t \rVert, &
\theta_i^t &= \operatorname{atan2}\bigl( \tilde{x}_i^t,\, -\tilde{z}_i^t \bigr), \\
\mathbf{v}_i^t &= \frac{\tilde{\mathbf{p}}_i^{t+1} - \tilde{\mathbf{p}}_i^{t-1}}{\tau^{t+1} - \tau^{t-1}}, &
d_{ij}^t &= \lVert \tilde{\mathbf{p}}_i^t - \tilde{\mathbf{p}}_j^t \rVert ,
\end{aligned}
\end{equation}
where the bearing $\theta$ is the horizontal angle from the forward axis and is positive to the right.
The camera heading is the horizontal rotation of the camera relative to the first frame,
\begin{equation}
\label{eq:heading}
\phi^t = \operatorname{atan2}\bigl( \mathbf{f}^{t\top} \mathbf{e}^{0},\; \mathbf{f}^{t\top} \mathbf{f}^{0} \bigr),
\end{equation}
where $\mathbf{f}^t$ and $\mathbf{e}^t$ are the forward and right axes of the camera at frame $t$ obtained as in Eq.~\eqref{eq:axes}; it therefore describes the camera motion independently of $r$.
Projecting geometry into the queried frame reduces 3D spatial reasoning to reading directional and metric attributes from text.

\providecolor{gainup}{HTML}{3F6FA6}\providecolor{gaindown}{HTML}{C62828}
\providecommand{\annup}[1]{{\scriptsize\textcolor{gainup}{(#1)}}}
\providecommand{\anndown}[1]{{\scriptsize\textcolor{gaindown}{(#1)}}}
\begin{table*}[t]
\centering
\caption{
\textbf{Comparison on spatio-temporal and spatial reasoning benchmarks.}
Accuracy (\%) of base models, expert models, and agentic methods on four spatio-temporal reasoning benchmarks and three spatial reasoning benchmarks.
Every benchmark is evaluated on a subset of 400 questions.
$^{\dagger}$The training split of the benchmark is included in the training data of the model; the result is excluded from the ranking and from Avg.
\colorbox{tabfirst}{Dark}, \colorbox{tabsecond}{medium}, and \colorbox{tabthird}{light} blue mark the best, second-best, and third-best results.
}
\label{tab:relwork_comparison}
\setnumcolw{V4D~\cite{zhou2025vlm4d}}{M.V.~\cite{lin2025mmsivideobenchholisticbenchmarkvideobased}}{O.S.~\cite{jia2026omnispatial}}
\providecommand{\gain}[2]{\begin{tabular}[c]{@{}c@{}}#1\\[-3pt]{\scriptsize(#2)}\end{tabular}}
\definecolor{gainup}{HTML}{3F6FA6}\definecolor{gaindown}{HTML}{C62828}
\providecommand{\gainup}[2]{\begin{tabular}[c]{@{}c@{}}#1\\[-3pt]{\scriptsize\textcolor{gainup}{(#2)}}\end{tabular}}
\providecommand{\gaindown}[2]{\begin{tabular}[c]{@{}c@{}}#1\\[-3pt]{\scriptsize\textcolor{gaindown}{(#2)}}\end{tabular}}
\providecommand{\relhdshift}{-0.5\dimexpr\aboverulesep+\belowrulesep+\cmidrulewidth\relax}
\providecommand{\relpairrule}{\noalign{\vskip-1pt}\arrayrulecolor{black!25}\cmidrule[0.3pt](lr){3-12}\arrayrulecolor{black}\noalign{\vskip-1pt}}
\renewcommand{\arraystretch}{0.9}
\resizebox{\linewidth}{!}{
\begin{tabular}{@{}c@{\hspace{2pt}}c@{\hspace{4pt}}lc *{7}{N{\numcolw}} c}
\toprule
 & & \multirow{2}{*}[\relhdshift]{Method} & \multirow{2}{*}[\relhdshift]{Backbone}
& \multicolumn{4}{c}{Spatio-temporal Reasoning} & \multicolumn{3}{c}{Spatial Reasoning} & \multirow{2}{*}[\relhdshift]{Avg.} \\
\cmidrule(lr){5-8} \cmidrule(lr){9-11}
& & & & DSI~\cite{zhang2025dsibenchbenchmarkdynamicspatial} & OSI~\cite{wu2026indoor} & M.V.~\cite{lin2025mmsivideobenchholisticbenchmarkvideobased} & V4D~\cite{zhou2025vlm4d} & M.C.~\cite{wang2025mindcube} & O.S.~\cite{jia2026omnispatial} & V.S.~\cite{li2025viewspatialbenchevaluatingmultiperspectivespatial} & \\
\midrule
\multirow{8}{*}{\rotatebox[origin=c]{90}{Expert model}}
& & VG-LLM~\cite{zheng2025learning} & Qwen2.5-VL-7B~\cite{bai2025qwen25vltechnicalreport}& 44.8 & 20.2 & 26.8 & 46.3 & 44.3 & 40.0 & 42.5 & 37.8 \\
& & VLM-3R~\cite{fan2026vlm3r} & LLaVA-Video-7B~\cite{zhang2025llavavideo} & 36.8 & 23.6 & 25.3 & 44.0 & 31.0 & 43.0 & 42.0 & 35.1 \\
& & GSM~\cite{zhou2025learningreason4ddynamic} & Qwen2.5-VL-7B~\cite{bai2025qwen25vltechnicalreport} & 40.5 & 26.8 & 25.3 & 47.3 & 35.3 & 41.3 & 36.3 & 36.1 \\
& & GeoSR3D~\cite{zhang2026geosr} & Qwen2.5-VL-7B~\cite{bai2025qwen25vltechnicalreport} & 43.8 & 21.9 & 24.8 & 47.5 & 44.3 & 41.3 & 41.8 & 37.9 \\
& & GeoSR4D~\cite{zhang2026geosr} & Qwen2.5-VL-7B~\cite{bai2025qwen25vltechnicalreport} & 41.0 & 24.3 & 29.3 & 46.0 & 45.3 & 41.3 & 36.0 & 37.6 \\
& & DynThinker~\cite{cao2026dynthinkerunifyingstatic3d} & Qwen3-VL-8B~\cite{bai2025qwen3vltechnicalreport} & 45.0 & 22.9 & 27.3 & 58.0 & 78.3$^{\dagger}$ & 45.5 & \tthird 48.8 & 41.2$^{\dagger}$ \\
& & MLLM-4D~\cite{yin2026mllmd} & Qwen3-VL-8B~\cite{bai2025qwen3vltechnicalreport} & 39.3 & \tsecond 37.7 & 27.3 & 59.3 & 27.8 & 39.0 & 41.3 & 38.8 \\
& & 4DThinker~\cite{chen20264dthinkerthinking4dimagery} & Qwen2.5-VL-3B~\cite{bai2025qwen25vltechnicalreport} & 29.0 & 19.0 & 22.5 & 35.8 & 23.0 & 34.3 & 27.8 & 27.3 \\
\midrule
\multirow{9}{*}[-2pt]{\rotatebox[origin=c]{90}{Agentic}}
& \multirow{3}{*}{\rotatebox[origin=c]{90}{\scriptsize\textit{Trained}}} & Think3D~\cite{zhang2026think3dthinkingspacespatial} & Qwen3-VL-4B~\cite{bai2025qwen3vltechnicalreport} & 37.3 & 24.5 & 25.8 & 54.5 & 37.0$^{\dagger}$ & 37.0 & 38.5 & 36.3$^{\dagger}$ \\
& & ViLaSR~\cite{wu2025reinforcing} & Qwen2.5-VL-7B~\cite{bai2025qwen25vltechnicalreport} & 41.5 & 25.4 & 29.5 & 46.5 & 31.3 & 38.5 & 33.3 & 35.1 \\
& & SpaceTools~\cite{Chen_2026_CVPR} & Qwen2.5-VL-3B~\cite{bai2025qwen25vltechnicalreport} & 29.5 & 18.2 & 25.0 & 35.5 & 32.5 & 40.3 & 37.5 & 31.2 \\
\cmidrule(lr){2-12}
& \multirow{6}{*}{\rotatebox[origin=c]{90}{\scriptsize\textit{Training-free}}} & SpatialClaw~\cite{cho2026spatialclaw} & Qwen3.5-0.8B~\cite{qwen35blog} & 27.5 & 18.6 & 22.8 & 36.0 & 36.2 & 41.5 & 34.2 & 31.0 \\
& & SpatialClaw~\cite{cho2026spatialclaw} & Qwen3.5-2B~\cite{qwen35blog} & 37.8 & 24.0 & 24.5 & 48.2 & 34.2 & 41.5 & 42.8 & 36.1 \\
& & SpatialClaw~\cite{cho2026spatialclaw} & Qwen3.5-4B~\cite{qwen35blog} & \tthird 53.8 & 29.9 & \tsecond 32.5 & \tthird 61.0 & \tthird 59.0 & 47.0 & 47.8 & \tthird 47.3 \\
& & S-Agent2~\cite{gong2026sagent20spatialreasoning} & Qwen3.5-4B~\cite{qwen35blog} & 52.8 & 34.4 & 28.8 & 52.5 & 56.8 & 41.8 & 43.3 & 44.3 \\
& & EvoSpatial~\cite{yu2026evospatialexperiencedrivenskilltool} & Qwen3.5-4B~\cite{qwen35blog} & 49.5 & \tthird 34.5 & 26.3 & 55.5 & \tsecond 60.5 & \tsecond 49.8 & 46.0 & 46.0 \\
& & MSSR~\cite{guo2026pursuing} & Qwen3.5-4B~\cite{qwen35blog} & 28.5 & 6.4 & 13.3 & 19.0 & 30.0 & 18.3 & 28.3 & 20.5 \\
\midrule\midrule
\multirow{12}{*}[-6pt]{\rotatebox[origin=c]{90}{\method}}
& & Base model & \multirow{2}{*}[-3pt]{Gemma 4 E4B~\cite{gemmateam2026gemma4}} & 38.0 & 23.1 & 24.5 & 49.5 & 40.3 & 42.5 & 42.3 & 37.2 \\
& & \textbf{Ours} & & \tsecond 56.5 & 33.0 & 28.8 & \tsecond 64.5 & 56.5 & 47.8 & \tsecond 50.3 & \tsecond 48.2 \\[-1.5pt]
& & & & \annup{+18.5} & \annup{+9.9} & \annup{+4.3} & \annup{+15.0} & \annup{+16.2} & \annup{+5.3} & \annup{+8.0} & \annup{+11.0} \\
\relpairrule
& & Base model & \multirow{2}{*}[-3pt]{Qwen3.5-0.8B~\cite{qwen35blog}} & 27.0 & 16.4 & 22.8 & 35.5 & 36.5 & 38.5 & 35.8 & 30.3 \\
& & \textbf{Ours} & & 32.5 & 27.6 & 20.3 & 46.5 & 41.3 & 41.5 & 39.3 & 35.6 \\[-1.5pt]
& & & & \annup{+5.5} & \annup{+11.2} & \anndown{$-$2.5} & \annup{+11.0} & \annup{+4.8} & \annup{+3.0} & \annup{+3.5} & \annup{+5.3} \\
\relpairrule
& & Base model & \multirow{2}{*}[-3pt]{Qwen3.5-2B~\cite{qwen35blog}} & 35.0 & 22.0 & 23.0 & 45.8 & 37.0 & 46.3 & 41.8 & 35.8 \\
& & \textbf{Ours} & & 43.3 & 32.0 & 26.3 & 55.8 & 44.0 & \tthird 49.0 & 44.0 & 42.0 \\[-1.5pt]
& & & & \annup{+8.3} & \annup{+10.0} & \annup{+3.3} & \annup{+10.0} & \annup{+7.0} & \annup{+2.7} & \annup{+2.2} & \annup{+6.2} \\
\relpairrule
& & Base model & \multirow{2}{*}[-3pt]{Qwen3.5-4B~\cite{qwen35blog}} & 38.3 & 32.2 & \tthird 30.0 & 60.5 & 38.5 & 48.5 & \tsecond 50.3 & 42.6 \\
& & \textbf{Ours} & & \tfirst 59.0 & \tfirst 39.1 & \tfirst 35.0 & \tfirst 69.3 & \tfirst 61.3 & \tfirst 53.8 & \tfirst 52.5 & \tfirst 52.8 \\[-1.5pt]
& & & & \annup{+20.7} & \annup{+6.9} & \annup{+5.0} & \annup{+8.8} & \annup{+22.8} & \annup{+5.3} & \annup{+2.2} & \annup{+10.2} \\
\bottomrule
\end{tabular}}
\end{table*}

\providecommand{\gain}[2]{\begin{tabular}[c]{@{}c@{}}#1\\[-3pt]{\scriptsize(#2)}\end{tabular}}
\providecolor{gainup}{HTML}{3F6FA6}\providecolor{gaindown}{HTML}{C62828}
\providecommand{\gainup}[2]{\begin{tabular}[c]{@{}c@{}}#1\\[-3pt]{\scriptsize\textcolor{gainup}{(#2)}}\end{tabular}}
\providecommand{\gaindown}[2]{\begin{tabular}[c]{@{}c@{}}#1\\[-3pt]{\scriptsize\textcolor{gaindown}{(#2)}}\end{tabular}}
\providecolor{gainup}{HTML}{3F6FA6}\providecolor{gaindown}{HTML}{C62828}
\providecommand{\annup}[1]{{\scriptsize\textcolor{gainup}{(#1)}}}
\providecommand{\anndown}[1]{{\scriptsize\textcolor{gaindown}{(#1)}}}
\providecommand{\annz}[1]{{\scriptsize(#1)}}
\begin{table}[t]
\centering
\caption{
\textbf{Results with larger backbones.}
With Qwen3.8-27B and Qwen3.8-Flash-Next, \method achieves accuracy competitive with SpatialClaw, while reducing latency by up to 10.6$\times$ with Qwen3.8-Flash-Next.
}
\label{tab:backbone_27b}
\setlength{\tabcolsep}{2.5pt}
\resizebox{\linewidth}{!}{
\begin{tabular}{l cccc ccc | c | c | cccc}
\toprule
\multirow{2}{*}{Method} & \multicolumn{4}{c}{Spatio-temporal} & \multicolumn{3}{c|}{Spatial} & \multirow{2}{*}{Avg.} & VLM & \multicolumn{4}{c}{Latency (s)} \\
\cmidrule(lr){2-5} \cmidrule(lr){6-8} \cmidrule(lr){11-14}
 & DSI & OSI & M.V. & V4D & M.C. & O.S. & V.S. & & calls & Mean & Median & Prefill & Decode \\
\midrule
\multicolumn{14}{l}{\textit{With Qwen3.8-27B}} \\
Base model & 47.8 & 35.7 & 37.0 & 72.0 & 41.5 & 54.0 & 54.8 & 49.0 & 1 & 9.7 & 6.1 & 0.68 & 8.4 \\
\arrayrulecolor{black!30}\midrule\arrayrulecolor{black}
SpatialClaw~\cite{cho2026spatialclaw} & \tfirst 62.5 & \tfirst 43.2 & \tfirst 42.8 & 77.0 & \tfirst 72.8 & \tfirst 62.3 & \tfirst 58.8 & \tfirst 59.9 & 14.5 & 162.5 & 132.6 & 2.90 & 140.0 \\
\textbf{Ours} ($n{=}5$) & 60.8 & 42.0 & 41.3 & \tfirst 77.8 & 72.5 & 59.3 & 58.3 & 58.8 & \tfirst 7.0 & \tfirst 22.4 & \tfirst 17.2 & \tfirst 2.61 & \tfirst 15.8 \\[-1.5pt]
 & \anndown{$-$1.7} & \anndown{$-$1.2} & \anndown{$-$1.5} & \annup{$+$0.8} & \anndown{$-$0.3} & \anndown{$-$3.0} & \anndown{$-$0.5} & \anndown{$-$1.1} & \annup{$\times$2.1} & \annup{$\times$7.3} & \annup{$\times$7.7} & \annup{$\times$1.1} & \annup{$\times$8.9} \\
\midrule
\multicolumn{14}{l}{\textit{With Qwen3.8-Flash-Next (125B)}} \\
Base model & 46.0 & 36.7 & 35.8 & 73.3 & 43.0 & 59.8 & 57.0 & 50.2 & 1 & 6.7 & 4.7 & 0.52 & 5.6 \\
\arrayrulecolor{black!30}\midrule\arrayrulecolor{black}
SpatialClaw~\cite{cho2026spatialclaw} & \tfirst 64.5 & \tfirst 43.8 & 41.0 & 76.0 & 68.3 & \tfirst 60.8 & \tfirst 61.0 & 59.3 & 14.6 & 126.3 & 114.6 & 2.29 & 101.0 \\
\textbf{Ours} ($n{=}5$) & 63.5 & 43.5 & \tfirst 41.5 & \tfirst 79.8 & \tfirst 76.3 & 59.5 & \tfirst 61.0 & \tfirst 60.7 & \tfirst 6.4 & \tfirst 15.0 & \tfirst 10.8 & \tfirst 1.88 & \tfirst 10.0 \\[-1.5pt]
 & \anndown{$-$1.0} & \anndown{$-$0.2} & \annup{$+$0.5} & \annup{$+$3.8} & \annup{$+$8.0} & \anndown{$-$1.3} & \annz{0.0} & \annup{$+$1.4} & \annup{$\times$2.3} & \annup{$\times$8.4} & \annup{$\times$10.6} & \annup{$\times$1.2} & \annup{$\times$10.2} \\
\bottomrule
\end{tabular}}
\end{table}

\newif\ifpawnvs
\pawnvstrue
\providecommand{\pawhdshift}{-0.5\dimexpr\aboverulesep+\belowrulesep+\cmidrulewidth\relax}
\begin{table}[t]
\centering
\caption{
\ifpawnvs
\textbf{Accuracy by question type on \benchname.}
\else
\textbf{Accuracy by question type on the video-based questions of \benchname.}
\fi
Accuracy (\%) of the Qwen3.5-4B base model, an expert model, agentic methods, and \method.
}
\label{tab:pawprints_real}
\resizebox{\linewidth}{!}{
\begin{tabular}{c lc c cc c c c}
\toprule
& \multirow{2}{*}[\pawhdshift]{Question Type} & \multirow{2}{*}[\pawhdshift]{$n$} & Base & \multicolumn{2}{c}{MLLM-4D} & \multirow{2}{*}[\pawhdshift]{Think3D} & \multirow{2}{*}[\pawhdshift]{SpatialClaw} & \multirow{2}{*}[\pawhdshift]{\textbf{Ours}} \\
\cmidrule(lr){5-6}
& & & model & SFT & RFT & & & \\
\midrule
\multirow{6}{*}{\rotatebox[origin=c]{90}{Video-based}}
& \multicolumn{8}{l}{\textit{Camera and object motion disentanglement}} \\
& Camera and Object Motion & 84  & 45.2 & \tsecond 57.1 & 53.6 & \tthird 54.8 & 48.8 & \tfirst 67.9 \\
& Frame-Shift Cause        & 120 & \tthird 35.8 & \tthird 35.8 & 33.3 & 28.3 & \tsecond 37.5 & \tfirst 55.8 \\
& Depth-Shift Cause        & 94  & \tthird 48.9 & \tthird 48.9 & 38.3 & 34.0 & \tsecond 54.3 & \tfirst 57.4 \\
\cmidrule(l){2-9}
& \multicolumn{8}{l}{\textit{Trajectory perception}} \\
& Trajectory Shape         & 62  & \tthird 25.8 & \tsecond 35.5 & \tsecond 35.5 & \tsecond 35.5 & \tthird 25.8 & \tfirst 41.9 \\
\midrule
\multirow{5}{*}{\rotatebox[origin=c]{90}{Novel-view}}
& \multicolumn{8}{l}{\textit{Novel-view reasoning}} \\
& Left--Right Order Change & 50  & \tsecond 52.0 & 26.0 & 30.0 & \tthird 32.0 & 28.0 & \tfirst 58.0 \\
& Occlusion Event Sequence & 50  & \tsecond 30.0 & \tfirst 36.0 & 24.0 & \tthird 28.0 & 22.0 & 24.0 \\
& Occluding Object         & 50  & \tfirst 46.0 & \tthird 34.0 & 32.0 & 22.0 & \tsecond 36.0 & 30.0 \\
& Relative Object Position & 50  & 4.0 & 14.0 & 14.0 & \tthird 16.0 & \tsecond 18.0 & \tfirst 24.0 \\
\midrule
& \textit{All video-based} & 360 & 39.7 & \tsecond 44.2 & 39.7 & 37.2 & \tthird 42.5 & \tfirst 56.7 \\
& \textit{All novel-view}  & 200 & \tsecond 33.0 & \tthird 27.5 & 25.0 & 24.5 & 26.0 & \tfirst 34.0 \\
\cmidrule(l){2-9}
& \textbf{All}             & 560 & \tthird 37.3 & \tsecond 38.2 & 34.5 & 32.7 & 36.6 & \tfirst 48.6 \\
\bottomrule
\end{tabular}}
\end{table}

\paragrapht{Noise filtering and compact serialization.}
VLMs are more easily misled by noisy perceptual estimates or verbose logs than by omitted entries.
We therefore omit objects that fail keyframe detection, mark barely visible masks as occluded rather than reporting unstable 3D coordinates, and fall back to the camera viewpoint whenever a reference object cannot be reliably tracked or oriented.
To bound context length without losing temporal endpoints, $G$ is serialized within a fixed character budget by writing the first and last frames in full and subsampling intermediate frames at a uniform temporal stride.
Full specifications are provided in the supplementary material.

\subsection{Parallel Answering with Majority Vote}
\label{sec:voting}
Ensembling multiple sampled responses reduces prediction variance, yet is costly for multi-step agents because diverging intermediate actions force each sample to execute a separate multi-turn loop.
In \method, perception and text graph construction are deterministic and executed once per query, and the VLM answers directly from $(V, Q, G)$ without generating code.
All $n$ samples therefore share an identical input prompt: the visual and textual context is processed once in a single shared prefill, while short answer responses are decoded in parallel.
We aggregate the $n$ predictions via majority voting for multiple-choice questions and median selection for numerical questions, improving stability with modest additional latency.

\subsection{\benchname{} Benchmark}
\label{sec:benchmark}

We additionally propose \benchname{}, a benchmark of 560 four-option multiple-choice questions over 363 clips. Its questions require reasoning about camera motion, object motion, and time jointly, and its viewpoint questions are posed not only from the perspective of an object in the scene but also from arbitrary camera viewpoints outside the video.
Question categories, data sources, ground-truth annotation, and statistics are provided in the supplementary material.
\section{Experiments}
\label{sec:exp}

\begin{figure*}[t]
    \centering
    \includegraphics[width=\linewidth]{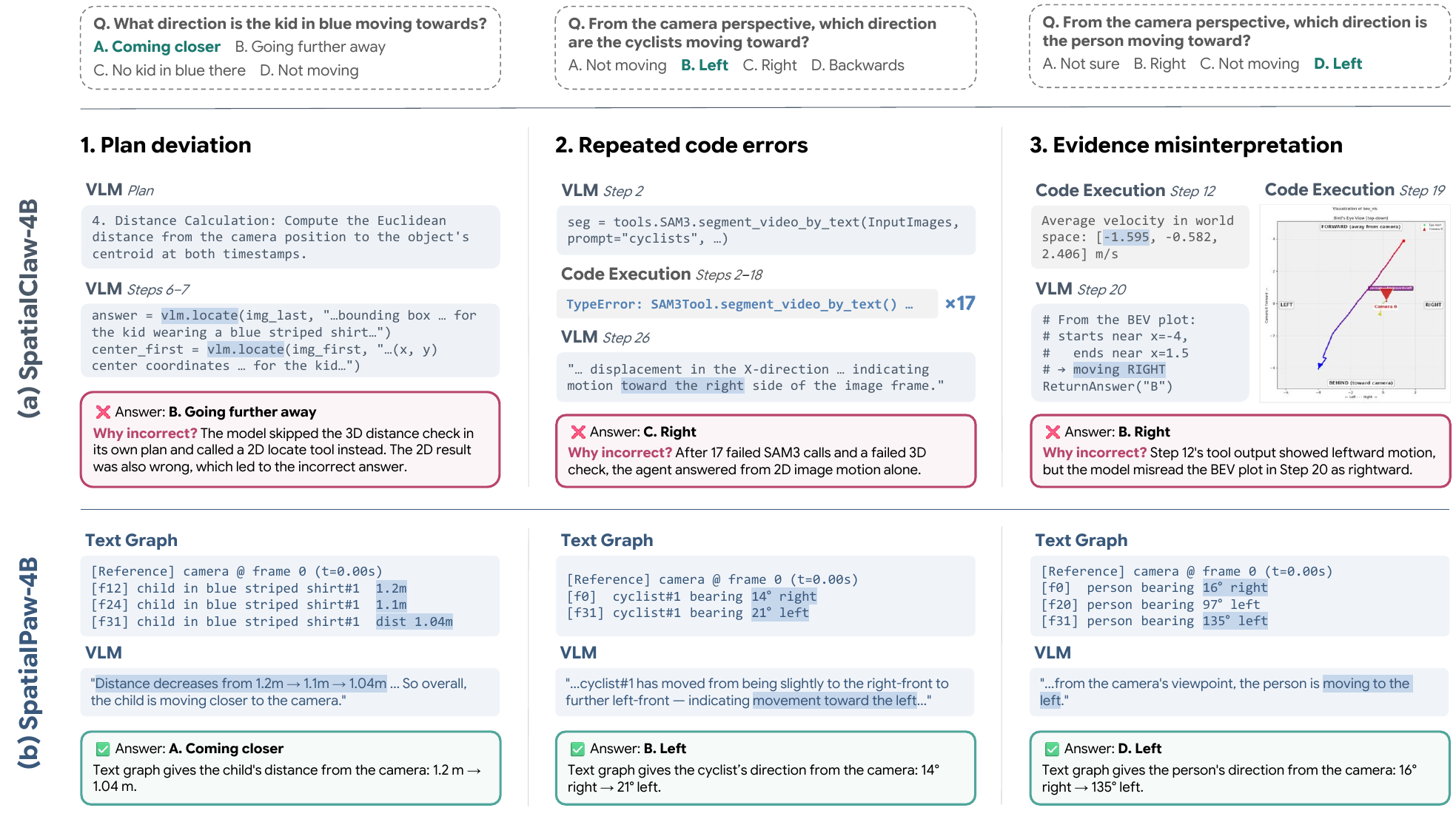}
    \caption{
        \textbf{Qualitative examples of SpatialClaw and \method{}.} Both use Qwen3.5-4B on the same VLM4D questions. SpatialClaw (a) fails due to the multi-step code errors, repeated tool calls, and misread outputs observed in Section~\ref{sec:analysis}, whereas \method{} (b) summarizes only the queried objects' viewpoint-aligned 3D positions and motion into a clean, compact text graph.
    }
    \label{claw_paw_example}
\end{figure*}

\definecolor{gainup}{HTML}{3F6FA6}
\providecommand{\latx}[2]{\begin{tabular}[c]{@{}c@{}}#1\\[-3pt]{\scriptsize\textcolor{gainup}{($\times$#2)}}\end{tabular}}
\providecolor{gainup}{HTML}{3F6FA6}\providecolor{gaindown}{HTML}{C62828}
\providecommand{\annup}[1]{{\scriptsize\textcolor{gainup}{(#1)}}}
\providecommand{\anndown}[1]{{\scriptsize\textcolor{gaindown}{(#1)}}}
\providecommand{\annz}[1]{{\scriptsize(#1)}}
\begin{table}[t]
\centering
\caption{
\textbf{Latency.}
Mean and median end-to-end time per question, the mean time spent on prefill, on decoding, and outside the VLM (tools), and the number of model calls per question, %
with Qwen3.5-4B, Qwen3.8-27B, and Qwen3.8-Flash-Next as the backbone.
Numbers in parentheses are the reduction factor relative to the second-best method with the same backbone.
}
\label{tab:latency}
\small
\setlength{\tabcolsep}{3.5pt}
\resizebox{\linewidth}{!}{
\begin{tabular}{l cc ccc c}
\toprule
\multirow{2}{*}{Method} & \multicolumn{2}{c}{Total (s)} & \multicolumn{3}{c}{Mean breakdown (s)} & \multirow{2}{*}{\#Calls} \\
\cmidrule(lr){2-3} \cmidrule(lr){4-6}
 & Mean & Median & Prefill & Decoding & Tools & \\
\midrule
\multicolumn{7}{l}{\textit{With Qwen3.5-4B}} \\
SpatialClaw~\cite{cho2026spatialclaw} & \tsecond 63.8 & \tsecond 30.2 & \tsecond 0.65 & \tthird 18.4 & \tthird 44.8 & \tsecond 11.2 \\
EvoSpatial~\cite{yu2026evospatialexperiencedrivenskilltool} & 71.9 & \tthird 60.1 & \tthird 0.89 & 49.2 & \tsecond 21.8 & \tthird 16.6 \\
S-Agent2~\cite{gong2026sagent20spatialreasoning} & \tthird 71.1 & 79.9 & 2.04 & \tsecond 15.6 & 53.5 & 31.3 \\
\textbf{Ours} & \tfirst 12.8 & \tfirst 11.2 & \tfirst 0.53 & \tfirst 6.9 & \tfirst 5.3 & \tfirst 6.9 \\[-1.5pt]
 & \annup{$\times$5.0} & \annup{$\times$2.7} & \annup{$\times$1.2} & \annup{$\times$2.3} & \annup{$\times$4.1} & \annup{$\times$1.6} \\
\midrule
\multicolumn{7}{l}{\textit{With Qwen3.8-27B}} \\
SpatialClaw~\cite{cho2026spatialclaw} & 162.5 & 132.6 & 2.90 & 140.0 & 19.6 & 14.5 \\
\textbf{Ours} & \tfirst 22.4 & \tfirst 17.2 & \tfirst 2.61 & \tfirst 15.8 & \tfirst 3.9 & \tfirst 7.0 \\[-1.5pt]
 & \annup{$\times$7.3} & \annup{$\times$7.7} & \annup{$\times$1.1} & \annup{$\times$8.9} & \annup{$\times$5.0} & \annup{$\times$2.1} \\
\midrule
\multicolumn{7}{l}{\textit{With Qwen3.8-Flash-Next (125B)}} \\
SpatialClaw~\cite{cho2026spatialclaw} & 126.3 & 114.6 & 2.29 & 101.0 & 23.0 & 14.6 \\
\textbf{Ours} & \tfirst 15.0 & \tfirst 10.8 & \tfirst 1.88 & \tfirst 10.0 & \tfirst 3.2 & \tfirst 6.4 \\[-1.5pt]
 & \annup{$\times$8.4} & \annup{$\times$10.6} & \annup{$\times$1.2} & \annup{$\times$10.2} & \annup{$\times$7.2} & \annup{$\times$2.3} \\
\bottomrule
\end{tabular}}
\end{table}
\subsection{Experimental Setup}
\label{sec:setup}
We evaluate across four video-based spatio-temporal reasoning benchmarks, DSI-Bench~\cite{zhang2025dsibenchbenchmarkdynamicspatial}, OSI-Bench~\cite{wu2026indoor}, MMSI-Video-Bench~\cite{lin2025mmsivideobenchholisticbenchmarkvideobased} (M.V.), and VLM4D~\cite{zhou2025vlm4d} (V4D), and three image-based spatial reasoning benchmarks, MindCube~\cite{wang2025mindcube} (M.C.), OmniSpatial~\cite{jia2026omnispatial} (O.S.), and ViewSpatial~\cite{li2025viewspatialbenchevaluatingmultiperspectivespatial} (V.S.), using the same randomly sampled 400 questions per benchmark for all methods, alongside our newly introduced \benchname{} benchmark.
Unless stated otherwise, reasoning mode is disabled for all VLMs, and all methods, including the baselines, take 32 uniformly sampled frames as input.
\method{} reconstructs geometry with Depth Anything~3~\cite{lin2026depth}, tracks the selected objects with SAM~3.1~\cite{carion2026sam}, and aggregates $n{=}5$ parallel answers.
All latencies are measured on NVIDIA H100 GPU.

\subsection{Main Results}
\label{sec:main_results}
Table~\ref{tab:relwork_comparison} compares \method{} against spatially fine-tuned expert models and multi-step agents.
Without task-specific training, \method{} with Qwen3.5-4B~\cite{qwen35blog} ranks first across all seven benchmarks.
None of the spatially fine-tuned expert models or training-based tool-use agents, even with larger backbones, surpasses the 4B base model in average accuracy, suggesting that spatial fine-tuning or learned tool policies on small-to-medium backbones may generalize less consistently across diverse benchmarks than providing explicit geometric evidence at inference time.
Comparing against training-free agents on the same 4B backbone helps isolate the effect of the multi-step loop.
Existing agents trail \method{} on every benchmark, and on several benchmarks they fall below the base VLM, likely because unrecovered code errors and noisy intermediate outputs can accumulate across turns (Figure~\ref{claw_paw_example}).
Compiling single-pass reconstruction and tracking into a filtered text graph improves over the base model across every benchmark, with the largest gains on tasks such as DSI-Bench and MindCube that often involve separating camera motion and reasoning from unobserved viewpoints.

\method{} also scales to larger backbones.
In Table~\ref{tab:backbone_27b}, we compare \method{} with SpatialClaw on Qwen3.8-27B and Qwen3.8-Flash-Next~\cite{qwen38}.
Whereas SpatialClaw executes multi-turn code across roughly twice as many model calls and repeated perception invocations, \method{} builds the text graph in a single pass.
\method{} improves substantially over both base models, remains competitive with SpatialClaw on Qwen3.8-27B, and surpasses it in average accuracy on Qwen3.8-Flash-Next, while substantially cutting inference latency on both backbones largely by avoiding multi-turn decoding.

\label{sec:pawprints}
Table~\ref{tab:pawprints_real} evaluates fine-grained spatial reasoning by question type on \benchname{} (Section~\ref{sec:benchmark}).
\method{} ranks first overall and on both splits.
On the video-based split, it achieves the highest accuracy across every category, covering both camera-object motion disentanglement and world-space trajectory perception, whereas MLLM-4D and multi-step agents yield limited gains or fall below the base model.
On the novel-view split, all spatially trained models and multi-step agents underperform the base VLM, whereas \method{} improves over it by reconstructing the external reference view jointly with the video and expressing the text graph directly in that camera's coordinate frame.
Stating 3D positions in an explicit, viewpoint-aligned frame may help relieve the VLM of implicitly separating camera and object motion or transforming coordinates, although errors often remain on occlusion queries when relevant occluders may be missed during selection and on trajectory shape queries where the model has to summarize per-frame coordinates into a global path.

\subsection{Ablations and Analysis}
\paragrapht{Single-pass perception and prefill substantially reduce decoding and tool latency.}
\label{sec:latency}
Table~\ref{tab:latency} decomposes per-question runtime into prefill, decoding, and external tool execution across model scales.
Prefill accounts for only a small fraction of end-to-end runtime across all methods, indicating that reading pre-computed textual geometry in prefill adds minimal overhead.
Instead, multi-step agents spend nearly all of their runtime on sequential multi-turn decoding and repeated perception calls.
Executing perception once and encoding the text graph in a shared prefill yields the lowest end-to-end latency at every scale. \method{} runs 2.7$\times$--7.1$\times$ faster in median latency than training-free agents at 4B, 7.7$\times$ faster than SpatialClaw at 27B, and up to 10.6$\times$ faster at 125B.

\paragrapht{Externalized spatial reasoning transfers across model families and smaller backbones.}
\label{sec:backbone}
Because \method{} requires no training, it applies directly across model families and smaller model scales (bottom block of Table~\ref{tab:relwork_comparison}).
When Gemma~4 E4B~\cite{gemmateam2026gemma4} performs both selection and answering, it achieves a $+$11.0-point average gain across all seven benchmarks, matching the improvement observed on Qwen3.5-4B.
Within the Qwen3.5 family, clear gains persist on smaller 2B and 0.8B backbones across nearly every benchmark, with only a slight drop on MMSI-Video-Bench at the smallest scale.
Notably, \method{} on the 2B backbone approaches the accuracy of the 4B base model and outperforms SpatialClaw across all shared backbones, suggesting that external geometric computation can partially compensate for reduced model capacity while avoiding code-generation failures.

\begin{table}[t]
\centering
\caption{
\textbf{Number of parallel answers.}
Average accuracy (\%) over the seven benchmarks, on the same 400 questions per benchmark, for $n$ parallel answers whose majority vote is the final answer.
Latency is the mean time per question with Qwen3.5-4B.
}
\label{tab:ensemble_verify}
\small
\setlength{\tabcolsep}{6pt}
\begin{tabular}{l ccccc}
\toprule
\multirow{2}{*}{Backbone} & \multicolumn{5}{c}{Ensemble size $n$} \\
\cmidrule(lr){2-6}
& 1 & 3 & 5 & 7 & 9 \\
\midrule
Gemma 4 E4B~\cite{gemmateam2026gemma4} & 46.5 & \tthird 47.8 & \tsecond 48.2 & \tsecond 48.2 & \tfirst 48.4 \\
Qwen3.5-0.8B~\cite{qwen35blog} & 32.1 & 34.9 & \tthird 35.6 & \tsecond 36.4 & \tfirst 37.3 \\
Qwen3.5-2B~\cite{qwen35blog} & 38.4 & 41.3 & \tthird 42.0 & \tsecond 42.2 & \tfirst 43.2 \\
Qwen3.5-4B~\cite{qwen35blog} & 50.4 & 51.8 & \tsecond 52.8 & \tfirst 52.9 & \tthird 52.7 \\
\midrule
\begin{tabular}[c]{@{}l@{}}Latency (s)\\[-2pt]{\scriptsize(Qwen3.5-4B~\cite{qwen35blog})}\end{tabular} & \tfirst 10.8 & \tsecond 12.0 & \tthird 12.8 & 13.6 & 13.9 \\  %
\bottomrule
\end{tabular}
\end{table}
\paragrapht{Parallel majority voting improves stability with modest latency overhead.}
\label{sec:ensemble}
Table~\ref{tab:ensemble_verify} examines the effect of varying the number of parallel answers $n$.
Even with a single answer, \method{} on Qwen3.5-4B already outperforms every baseline in Table~\ref{tab:relwork_comparison}.
Sampling $n{=}5$ answers in parallel consistently improves accuracy across all backbones while adding only 2.0\,s per question on 4B because all samples share a single prefill of the video and text graph.
Accuracy saturates at a moderate ensemble size on Qwen3.5-4B and Gemma~4 E4B, whereas smaller 2B and 0.8B backbones continue to gain up to $+$5.2 points at $n{=}9$, suggesting that parallel voting may be particularly helpful when single-sample variance is higher.

\newcommand{\tablesonpageeight}{\ifnum\value{page}<8 \afterpage{\tablesonpageeight}\else

\begin{table}[t]
\centering
\caption{
\textbf{Pipeline ablation.}
Accuracy (\%) with Qwen3.5-4B.
Rows (I)--(IV) each remove one component of the pipeline, as described in the text, and the number in parentheses is the difference from \textbf{Ours}.
}
\label{tab:pipeline_ablation}
\providecommand{\tgd}[1]{{\scriptsize(#1)}}
\providecommand{\gain}[2]{\begin{tabular}[c]{@{}c@{}}#1\\[-3pt]{\scriptsize(#2)}\end{tabular}}
\providecolor{gaindown}{HTML}{C62828}%
\providecommand{\gaindown}[2]{\begin{tabular}[c]{@{}c@{}}#1\\[-3pt]{\scriptsize\textcolor{gaindown}{(#2)}}\end{tabular}}
\newlength{\pablnow}\settowidth{\pablnow}{(IV)\ \,}
\providecommand{\pablno}[1]{\makebox[\pablnow][l]{#1}}
\providecommand{\pablhdshift}{-0.5\dimexpr\aboverulesep+\belowrulesep+\cmidrulewidth\relax}
\setlength{\tabcolsep}{3pt}
\resizebox{\linewidth}{!}{
\begin{tabular}{l cccc ccc | l}
\toprule
\multirow{2}{*}[\pablhdshift]{Method} & \multicolumn{4}{c}{Spatio-temporal} & \multicolumn{3}{c|}{Spatial} & \multicolumn{1}{c}{\multirow{2}{*}[\pablhdshift]{Avg.}} \\  %
\cmidrule(lr){2-5} \cmidrule(lr){6-8}
 & DSI & OSI & M.V. & V4D & M.C. & O.S. & V.S. & \\
\midrule
Video only & 38.3 & 32.2 & 30.0 & 60.5 & 38.5 & 48.5 & 50.3 & 42.6 \\
\textbf{Ours} & 59.0 & 39.1 & 35.0 & 69.3 & 61.3 & 53.8 & 52.5 & 52.8 \\
\midrule
\pablno{(I)}w/o selection & 61.0 & 34.1 & 33.3 & 64.3 & 62.3 & 52.0 & 49.0 & 50.8\,\tgd{$-$2.0} \\
\pablno{(II)}w/o question & 60.0 & 35.4 & 32.5 & 71.5 & 59.8 & 48.0 & 48.0 & 50.7\,\tgd{$-$2.1} \\
\pablno{(III)}w/o keyframes & 55.3 & 36.2 & 33.8 & 72.3 & 60.8 & 55.3 & 53.5 & 52.4\,\tgd{$-$0.4} \\
\begin{tabular}[c]{@{}l@{}}\pablno{(IV)}w/o viewpoint\\\pablno{}centering\end{tabular} & 58.5 & 37.1 & 33.8 & 72.5 & 59.5 & 49.8 & 44.0 & 50.7\,\tgd{$-$2.1} \\
\bottomrule
\end{tabular}}
\end{table}
\fi}
\tablesonpageeight

\paragrapht{Question-conditioned selection and viewpoint centering improve accuracy, while keyframes reduce detection cost.}
\label{sec:pipeline_ablation}
Table~\ref{tab:pipeline_ablation} ablates the components of our pipeline on Qwen3.5-4B, with rows numbered (I) to (IV).
In (I), we remove object selection and tracking, so the text graph records only camera motion. This variant preserves accuracy on ego-motion benchmarks such as DSI-Bench and MindCube but lowers performance on object localization and motion benchmarks such as OSI-Bench and VLM4D.
In (II), the VLM selects salient objects from the video without reading the question. This variant tracks more than twice as many objects per query yet lowers accuracy, especially on OmniSpatial and ViewSpatial, likely because task-irrelevant objects introduce clutter and, without the question, the VLM cannot specify the object-centric viewpoint that allocentric questions require.
In (III), open-vocabulary detection runs on every frame rather than only on the selected keyframes. Average accuracy remains nearly unchanged, while the number of SAM~3.1 detection calls per query increases 3.4$\times$, indicating that keyframe selection reduces detection cost with little impact on accuracy.
In (IV), all coordinates are kept in the camera frame instead of being expressed in the selected reference viewpoint. This degrades overall accuracy, with an 8.5-point drop on ViewSpatial, suggesting that explicit coordinate transformation helps reasoning from perspectives other than the camera's.
See the supplementary material for more details.

\section{Conclusion}
\label{sec:conclusion}

We presented \method, a training-free framework that mitigates the multi-turn decoding latency, repeated perception calls, and code-execution errors of multi-step spatial agents by performing spatial reasoning on the VLM's behalf in a single pass.
Without task-specific training, \method with a 4B backbone ranks first across seven benchmarks, outperforming spatially fine-tuned models and training-based agents while running 2.7$\times$ to 7.1$\times$ faster than training-free agents, and scales across model families and backbones from 0.8B to 125B at up to 10.6$\times$ lower latency.

\section*{LLM Usage Statement}
We used Claude (Anthropic) and ChatGPT (OpenAI) to edit and refine text, code, experiment scripts and analyses, figures, and data preparation produced by the authors, and we gave the manuscript to ChatGPT to obtain reviewer-style feedback.
No LLM was used for related work and citations or for research ideas, hypotheses, claims, or conclusions.
The authors designed the study, reviewed all code, results, and text, and take full responsibility for the content.  %
{
    \small
    \bibliographystyle{ieeenat_fullname}
    \bibliography{main}

@misc{wang2025mindcube,
      title={MindCube: Spatial Mental Modeling from Limited Views},
      author={Qineng Wang and Baiqiao Yin and Pingyue Zhang and Jianshu Zhang and Kangrui Wang and Zihan Wang and Jieyu Zhang and Keshigeyan Chandrasegaran and Han Liu and Ranjay Krishna and Saining Xie and Jiajun Wu and Li Fei-Fei and Manling Li},
      year={2025},
      eprint={2506.21458},
      archivePrefix={arXiv},
      primaryClass={cs.AI},
      url={https://arxiv.org/abs/2506.21458},
}

@inproceedings{
    yin2026mllmd,
    title={{MLLM}-4D: Towards Visual-based Spatial-Temporal Intelligence},
    author={Xingyilang Yin and Chengzhengxu Li and Jiahao Chang and Chi-Man Pun and Xiaodong Cun},
    booktitle={Forty-third International Conference on Machine Learning},
    year={2026},
    url={https://openreview.net/forum?id=tBYIaHHTqq}
}

@inproceedings{zhou2025vlm4d,
    title={VLM4D: Towards Spatiotemporal Awareness in Vision Language Models},
    author={Zhou, Shijie and Vilesov, Alexander and He, Xuehai and Wan, Ziyu and Zhang, Shuwang and Nagachandra, Aditya and Chang, Di and Chen, Dongdong and Wang, Eric Xin and Kadambi, Achuta},
    booktitle={Proceedings of the IEEE/CVF international conference on computer vision},
    pages={8600--8612},
    year={2025}
}

@inproceedings{yang20264d,
  title={4D-RGPT: Toward Region-level 4D Understanding via Perceptual Distillation},
  author={Yang, Chiao-An and Hachiuma, Ryo and Liu, Sifei and Radhakrishnan, Subhashree and Yeh, Raymond A and Wang, Yu-Chiang Frank and Chen, Min-Hung},
  booktitle={Proceedings of the IEEE/CVF Conference on Computer Vision and Pattern Recognition},
  pages={31042--31053},
  year={2026}
}

@inproceedings{
    li2025seetrek,
    title={See\&Trek: Training-Free Spatial Prompting for Multimodal Large Language Model},
    author={Pengteng Li and Pinhao Song and Wuyang Li and Huizai Yao and Weiyu Guo and Yijie Xu and Dugang Liu and Hui Xiong},
    booktitle={The Thirty-ninth Annual Conference on Neural Information Processing Systems},
    year={2025},
    url={https://openreview.net/forum?id=2exr4mlbx1}
}

@misc{huang2026video2layoutrecallreconstructmetricgrounded,
      title={Video2Layout: Recall and Reconstruct Metric-Grounded Cognitive Map for Spatial Reasoning}, 
      author={Yibin Huang and Wang Xu and Wanyue Zhang and Helu Zhi and Jingjing Huang and Yangbin Xu and Yangang Sun and Conghui Zhu and Tiejun Zhao},
      year={2026},
      eprint={2511.16160},
      archivePrefix={arXiv},
      primaryClass={cs.CV},
      url={https://arxiv.org/abs/2511.16160}, 
}

@inproceedings{fan2026vlm3r,
  title={VLM-3R: Vision-Language Models Augmented with Instruction-Aligned 3D Reconstruction},
  author={Fan, Zhiwen and Zhang, Jian and Li, Renjie and Zhang, Junge and Chen, Runjin and Hu, Hezhen and Wang, Kevin and Wang, Peihao and Qu, Huaizhi and Zhou, Shijie and Wang, Dilin and Yan, Zhicheng and Xu, Hongyu and Theiss, Justin and Chen, Tianlong and Li, Jiachen and Tu, Zhengzhong and Wang, Zhangyang and Ranjan, Rakesh},
  booktitle={Proceedings of the IEEE/CVF Conference on Computer Vision and Pattern Recognition},
  pages={31054--31065},
  year={2026}
}

@article{milivojevic2026graphwrit3r,
  title   = {GraphWrit3R: End-to-End 3D Scene Graph Writing},
  author  = {Milivojevic, Luka and Popovic, Nikola and Deb Sarkar, Sayan and Koch, Sebastian and Armeni, Iro and Van Gool, Luc and Paudel, Danda Pani},
  journal = {40th Conference on Neural Information Processing Systems (NeurIPS 2026)},
  year    = {2026}
}

@misc{ma2025spatialreasonerexplicitgeneralizable3d,
      title={SpatialReasoner: Towards Explicit and Generalizable 3D Spatial Reasoning}, 
      author={Wufei Ma and Yu-Cheng Chou and Qihao Liu and Xingrui Wang and Celso de Melo and Jianwen Xie and Alan Yuille},
      year={2025},
      eprint={2504.20024},
      archivePrefix={arXiv},
      primaryClass={cs.CV},
      url={https://arxiv.org/abs/2504.20024}, 
}

@inproceedings{
    zheng2025learning,
    title={Learning from Videos for 3D World: Enhancing {MLLM}s with 3D Vision Geometry Priors},
    author={Duo Zheng and Shijia Huang and Yanyang Li and Liwei Wang},
    booktitle={The Thirty-ninth Annual Conference on Neural Information Processing Systems},
    year={2025},
    url={https://openreview.net/forum?id=oUYmk8WaG0}
}

@inproceedings{zhang2026geosr,
  title     = {Make Geometry Matter for Spatial Reasoning},
  author    = {Zhang, Shihua and Shen, Qiuhong and Wang, Shizun and Pan, Tianbo and Wang, Xinchao},
  booktitle = {Proceedings of the European Conference on Computer Vision (ECCV)},
  year      = {2026}
}

@misc{cao2026dynthinkerunifyingstatic3d,
      title={DynThinker: Unifying Static 3D and Dynamic 4D Spatial Reasoning}, 
      author={Qihang Cao and Haoyuan Li and Zihan Guo and Sensen Gao and Zihui Gao and Huixin Zhang and Fan He and Jianhua Han and Hang Xu and Xiaodan Liang and Jia-Wang Bian},
      year={2026},
      eprint={2610.20598},
      archivePrefix={arXiv},
      primaryClass={cs.CV},
      url={https://arxiv.org/abs/2610.20598}, 
}

@misc{gong2026sagent20spatialreasoning,
      title={S-Agent 2.0: Spatial Reasoning with a General Coding Agent}, 
      author={Rui Gong and Ruoyu Wang and Yalun Dai and Hao Li and Sidi Yang and Qihao Zhao and Hongyu Li and Zeyang Guan and Fangzhou Hong and Zhaoxi Chen and Kim-Hui Yap and Ziwei Liu},
      year={2026},
      eprint={2610.28354},
      archivePrefix={arXiv},
      primaryClass={cs.AI},
      url={https://arxiv.org/abs/2610.28354}, 
}

@misc{dai2026sagentspatialtooluseelicits,
      title={S-Agent: Spatial Tool-Use Elicits Reasoning for Spatial Intelligence}, 
      author={Yalun Dai and Hao Li and Shulin Tian and Runmao Yao and Yuhao Dong and Fangzhou Hong and Zhaoxi Chen and Fangfu Liu and Tao Wang and Kim-Hui Yap and Ziwei Liu},
      year={2026},
      eprint={2606.20515},
      archivePrefix={arXiv},
      primaryClass={cs.CV},
      url={https://arxiv.org/abs/2606.20515}, 
}

@article{cho2026spatialclaw,
  title   = {SpatialClaw: Rethinking Action Interface for Agentic Spatial Reasoning},
  author  = {Cho, Seokju and Hachiuma, Ryo and Badki, Abhishek and
             Su, Hang and Lee, Byung-Kwan and Song, Chan Hee and
             Liu, Sifei and Radhakrishnan, Subhashree and Kim, Seungryong and
             Wang, Yu-Chiang Frank and Chen, Min-Hung},
  journal = {arXiv preprint},
  year    = {2026}
}

@misc{yu2026evospatialexperiencedrivenskilltool,
      title={EvoSpatial: Experience-Driven Skill and Tool Evolution for Spatial Reasoning Agents}, 
      author={Bin Yu and Shijie Lian and Zhaolong Shen and Xiaopeng Lin and Yao Zhang and Haishan Liu and Haotian Li and Yuliang Wei and Kai Hu and Yichao Du and Zhirui Zhang and Bailing Wang and Kai Chen},
      year={2026},
      eprint={2610.16679},
      archivePrefix={arXiv},
      primaryClass={cs.CV},
      url={https://arxiv.org/abs/2610.16679}, 
}

@article{openvlharness2026,
  title   = {OpenVLHarness: Real World Visual Agentic Tool-Use with Multimodal Memory},
  author  = {Zhou, Yu and Yang, Cheng-Fu and Sun, Rui and Wu, Di and Peng, Sibo and Zhang, Mingyang and Yang, Zhen and Zhang, Ruiyi and Peng, Nanyun and Gan, Zhe and Chang, Kai-Wei},
  journal = {arXiv preprint arXiv:2610.26860},
  year    = {2026},
  url     = {https://arxiv.org/abs/2610.26860}
}

@misc{zhou2025learningreason4ddynamic,
      title={Learning to Reason in 4D: Dynamic Spatial Understanding for Vision Language Models}, 
      author={Shengchao Zhou and Yuxin Chen and Yuying Ge and Wei Huang and Jiehong Lin and Ying Shan and Xiaojuan Qi},
      year={2025},
      eprint={2512.20557},
      archivePrefix={arXiv},
      primaryClass={cs.CV},
      url={https://arxiv.org/abs/2512.20557}, 
}

@misc{chen20264dthinkerthinking4dimagery,
      title={4DThinker: Thinking with 4D Imagery for Dynamic Spatial Understanding}, 
      author={Zhangquan Chen and Manyuan Zhang and Xinlei Yu and Xiang An and Bo Li and Xin Xie and ZiDong Wang and Mingze Sun and Shuang Chen and Hongyu Li and Xiaobin Hu and Ruqi Huang},
      year={2026},
      eprint={2605.05997},
      archivePrefix={arXiv},
      primaryClass={cs.CV},
      url={https://arxiv.org/abs/2605.05997}, 
}

@misc{wang2025videostrreinforcingmllmsvideo,
      title={Video-STR: Reinforcing MLLMs in Video Spatio-Temporal Reasoning with Relation Graph}, 
      author={Wentao Wang and Heqing Zou and Tianze Luo and Rui Huang and Yutian Zhao and Zhuochen Wang and Hansheng Zhang and Chengwei Qin and Yan Wang and Lin Zhao and Huaijian Zhang},
      year={2025},
      eprint={2510.10976},
      archivePrefix={arXiv},
      primaryClass={cs.AI},
      url={https://arxiv.org/abs/2510.10976}, 
}

@misc{ruan2026world2mindcognitiontoolkitallocentric,
      title={World2Mind: Cognition Toolkit for Allocentric Spatial Reasoning in Foundation Models}, 
      author={Shouwei Ruan and Bin Wang and Zhenyu Wu and Qihui Zhu and Yuxiang Zhang and Hang Su and Yubin Wang},
      year={2026},
      eprint={2603.09774},
      archivePrefix={arXiv},
      primaryClass={cs.AI},
      url={https://arxiv.org/abs/2603.09774}, 
}

@misc{li2026skill3devolvingsceneawareskills,
      title={Skill-3D: Evolving Scene-Aware Skills for Agentic 3D Spatial Reasoning}, 
      author={Haoyuan Li and Zhengdong Hu and Jun Wang and Hehe Fan and Yi Yang},
      year={2026},
      eprint={2606.07436},
      archivePrefix={arXiv},
      primaryClass={cs.CV},
      url={https://arxiv.org/abs/2606.07436}, 
}

@misc{zhou2026spatialbrainspatialintelligencegrowing,
      title={SpatialBrain: Spatial Intelligence Growing from Experience}, 
      author={Yifan Zhou and Ziyang Gong and Xiaojun Ye and Yifei Liu and Donggang Li and Xiaolong Zhou and Zhihang Zhong and Xue Yang},
      year={2026},
      eprint={2610.29317},
      archivePrefix={arXiv},
      primaryClass={cs.AI},
      url={https://arxiv.org/abs/2610.29317}, 
}

@misc{zhang2026think3dthinkingspacespatial,
      title={Think3D: Thinking with Space for Spatial Reasoning}, 
      author={Zaibin Zhang and Yuhan Wu and Lianjie Jia and Yifan Wang and Zhongbo Zhang and Yijiang Li and Binghao Ran and Fuxi Zhang and Zhuohan Sun and Yizhuang Peng and Zhenfei Yin and Lijun Wang and Huchuan Lu},
      year={2026},
      eprint={2601.13029},
      archivePrefix={arXiv},
      primaryClass={cs.CV},
      url={https://arxiv.org/abs/2601.13029}, 
}

@inproceedings{
    wu2025reinforcing,
    title={Reinforcing Spatial Reasoning in Vision-Language Models with Interwoven Thinking and Visual Drawing},
    author={Junfei Wu and Jian Guan and Kaituo Feng and Qiang Liu and Shu Wu and Liang Wang and Wei Wu and Tieniu Tan},
    booktitle={The Thirty-ninth Annual Conference on Neural Information Processing Systems},
    year={2025},
    url={https://openreview.net/forum?id=yyWeSAsOhs}
}

@InProceedings{Chen_2026_CVPR,
    author    = {Chen, Siyi and Uy, Mikaela Angelina and Song, Chan Hee and Ladhak, Faisal and Murali, Adithyavairavan and Qu, Qing and Birchfield, Stan and Blukis, Valts and Tremblay, Jonathan},
    title     = {SpaceTools: Tool-Augmented Spatial Reasoning via Double Interactive RL},
    booktitle = {Proceedings of the IEEE/CVF Conference on Computer Vision and Pattern Recognition (CVPR)},
    month     = {June},
    year      = {2026},
    pages     = {37109-37120}
}

@inproceedings{
    guo2026pursuing,
    title={Pursuing Minimal Sufficiency in Spatial Reasoning},
    author={Yejie Guo and Yunzhong Hou and Wufei Ma and Meng Tang and Ming-Hsuan Yang},
    booktitle={The Fourteenth International Conference on Learning Representations},
    year={2026},
    url={https://openreview.net/forum?id=bZAKJwyn1n}
}

@misc{horton2026r3dquantitative3dspatial,
      title={R3D: Quantitative 3D Spatial Reasoning for Egocentric Wearables}, 
      author={Maxwell Horton and Wei Lu and Quan Tran and Yury Astashonok and Kirmani Ahmed and Babak Damavandi and Anuj Kumar and Xiao Zhang and Seungwhan Moon},
      year={2026},
      eprint={2607.02921},
      archivePrefix={arXiv},
      primaryClass={cs.CV},
      url={https://arxiv.org/abs/2607.02921}, 
}

@InProceedings{Song_2025_CVPR,
    author    = {Song, Chan Hee and Blukis, Valts and Tremblay, Jonathan and Tyree, Stephen and Su, Yu and Birchfield, Stan},
    title     = {RoboSpatial: Teaching Spatial Understanding to 2D and 3D Vision-Language Models for Robotics},
    booktitle = {Proceedings of the IEEE/CVF Conference on Computer Vision and Pattern Recognition (CVPR)},
    month     = {June},
    year      = {2025},
    pages     = {15768-15780}
}

@misc{shi2025hribenchbenchmarkingvisionlanguagemodels,
      title={HRIBench: Benchmarking Vision-Language Models for Real-Time Human Perception in Human-Robot Interaction}, 
      author={Zhonghao Shi and Enyu Zhao and Nathaniel Dennler and Jingzhen Wang and Xinyang Xu and Kaleen Shrestha and Mengxue Fu and Daniel Seita and Maja Matarić},
      year={2025},
      eprint={2506.20566},
      archivePrefix={arXiv},
      primaryClass={cs.RO},
      url={https://arxiv.org/abs/2506.20566}, 
}

@misc{huang2024vincirealtimeembodiedsmart,
      title={Vinci: A Real-time Embodied Smart Assistant based on Egocentric Vision-Language Model}, 
      author={Yifei Huang and Jilan Xu and Baoqi Pei and Yuping He and Guo Chen and Lijin Yang and Xinyuan Chen and Yaohui Wang and Zheng Nie and Jinyao Liu and Guoshun Fan and Dechen Lin and Fang Fang and Kunpeng Li and Chang Yuan and Yali Wang and Yu Qiao and Limin Wang},
      year={2024},
      eprint={2412.21080},
      archivePrefix={arXiv},
      primaryClass={cs.CV},
      url={https://arxiv.org/abs/2412.21080}, 
}

@misc{liu2026parseexecuteefficientspatial,
      title={Parse Before You Execute: Efficient Spatial Reasoning with Executable Primitives}, 
      author={Xiwei Liu and Yulong Li and Xinling Zhuang and Xuhui Li and Yichen Li and Haolin Yang and Zhixiang Lu and Yutong Xie},
      year={2026},
      eprint={2610.41389},
      archivePrefix={arXiv},
      primaryClass={cs.CV},
      url={https://arxiv.org/abs/2610.41389}, 
}

@inproceedings{wu2026indoor,
    title={From Indoor to Open World: Revealing the Spatial Reasoning Gap in MLLMs},
    author={Mingrui Wu and Zhaozhi Wang and Fangjinhua Wang and Jiaolong Yang and Marc Pollefeys and Tong Zhang},
    booktitle={CVPR},
    year={2026}
}

@article{yang2024think,
    title={{Thinking in Space: How Multimodal Large Language Models See, Remember and Recall Spaces}},
    author={Yang, Jihan and Yang, Shusheng and Gupta, Anjali and Han, Rilyn and Fei-Fei, Li and Xie, Saining},
    year={2024},
    journal={arXiv preprint arXiv:2412.14171},
}

@inproceedings{yang2025mmsi,
  title={MMSI-Bench: A Benchmark for Multi-Image Spatial Intelligence},
  author={Yang, Sihan and Xu, Runsen and Xie, Yiman and Yang, Sizhe and Li, Mo and Lin, Jingli and Zhu, Chenming and Chen, Xiaochen and Duan, Haodong and Yue, Xiangyu and Lin, Dahua and Wang, Tai and Pang, Jiangmiao},
  booktitle={ICLR},
  year={2025}
}

@misc{zhang2025dsibenchbenchmarkdynamicspatial,
      title={DSI-Bench: A Benchmark for Dynamic Spatial Intelligence}, 
      author={Ziang Zhang and Zehan Wang and Guanghao Zhang and Weilong Dai and Yan Xia and Ziang Yan and Minjie Hong and Zhou Zhao},
      year={2025},
      eprint={2510.18873},
      archivePrefix={arXiv},
      primaryClass={cs.CV},
      url={https://arxiv.org/abs/2510.18873}, 
}

@article{trace4d2026,
  title   = {Trace4D: Grounded Spatiotemporal Reasoning via 4D State Sequences},
  author  = {Jang, Wooseok and Kim, Seungryong and Lu, Yan and Ji, Lei},
  journal = {arXiv preprint},
  year    = {2026}
}

@misc{lin2025mmsivideobenchholisticbenchmarkvideobased,
        title={MMSI-Video-Bench: A Holistic Benchmark for Video-Based Spatial Intelligence}, 
        author={Jingli Lin and Runsen Xu and Shaohao Zhu and Sihan Yang and Peizhou Cao and Yunlong Ran and Miao Hu and Chenming Zhu and Yiman Xie and Yilin Long and Wenbo Hu and Dahua Lin and Tai Wang and Jiangmiao Pang},
        year={2025},
        eprint={2512.10863},
        archivePrefix={arXiv},
        primaryClass={cs.CV},
        url={https://arxiv.org/abs/2512.10863}, 
  }

@inproceedings{wang2025koala,
  title={Koala-36m: A large-scale video dataset improving consistency between fine-grained conditions and video content},
  author={Wang, Qiuheng and Shi, Yukai and Ou, Jiarong and Chen, Rui and Lin, Ke and Wang, Jiahao and Jiang, Boyuan and Yang, Haotian and Zheng, Mingwu and Tao, Xin and others},
  booktitle={2025 IEEE/CVF Conference on Computer Vision and Pattern Recognition (CVPR)},
  pages={8428--8437},
  year={2025},
  organization={IEEE}
}

@inproceedings{sun2020scalability,
  title={Scalability in perception for autonomous driving: Waymo open dataset},
  author={Sun, Pei and Kretzschmar, Henrik and Dotiwalla, Xerxes and Chouard, Aurelien and Patnaik, Vijaysai and Tsui, Paul and Guo, James and Zhou, Yin and Chai, Yuning and Caine, Benjamin and others},
  booktitle={2020 IEEE/CVF Conference on Computer Vision and Pattern Recognition (CVPR)},
  pages={2443--2451},
  year={2020},
  organization={IEEE}
}

@inproceedings{li2025sti,
  title={Sti-bench: Are mllms ready for precise spatial-temporal world understanding?},
  author={Li, Yun and Zhang, Yiming and Lin, Tao and Liu, XiangRui and Cai, Wenxiao and Liu, Zheng and Zhao, Bo},
  booktitle={2025 IEEE/CVF International Conference on Computer Vision (ICCV)},
  pages={5622--5632},
  year={2025},
  organization={IEEE}
}

@inproceedings{ravi2025sam,
  title={Sam 2: Segment anything in images and videos},
  author={Ravi, Nikhila and Gabeur, Valentin and Hu, Yuan-Ting and Hu, Ronghang and Ryali, Chaitanya and Ma, Tengyu and Khedr, Haitham and R{\"a}dle, Roman and Rolland, Chloe and Gustafson, Laura and others},
  booktitle={International Conference on Learning Representations},
  volume={2025},
  pages={28085--28128},
  year={2025}
}

@inproceedings{song2023total,
  title={Total-recon: Deformable scene reconstruction for embodied view synthesis},
  author={Song, Chonghyuk and Yang, Gengshan and Deng, Kangle and Zhu, Jun-Yan and Ramanan, Deva},
  booktitle={2023 IEEE/CVF International Conference on Computer Vision (ICCV)},
  pages={17625--17636},
  year={2023},
  organization={IEEE}
}

@inproceedings{zheng2023pointodyssey,
  title={Pointodyssey: A large-scale synthetic dataset for long-term point tracking},
  author={Zheng, Yang and Harley, Adam W and Shen, Bokui and Wetzstein, Gordon and Guibas, Leonidas J},
  booktitle={2023 IEEE/CVF International Conference on Computer Vision (ICCV)},
  pages={19798--19808},
  year={2023},
  organization={IEEE}
}

@inproceedings{karaev2023dynamicstereo,
  title={Dynamicstereo: Consistent dynamic depth from stereo videos},
  author={Karaev, Nikita and Rocco, Ignacio and Graham, Benjamin and Neverova, Natalia and Vedaldi, Andrea and Rupprecht, Christian},
  booktitle={2023 IEEE/CVF Conference on Computer Vision and Pattern Recognition (CVPR)},
  pages={13229--13239},
  year={2023},
  organization={IEEE}
}

@article{huang2026thinking,
  title={Thinking in dynamics: How multimodal large language models perceive, track, and reason dynamics in physical 4d world},
  author={Huang, Yuzhi and Wen, Kairun and Gao, Rongxin and Liu, Dongxuan and Lou, Yibin and Wu, Jie and Xu, Jing and Zhang, Jian and Yang, Zheng and Lin, Yunlong and others},
  journal={arXiv preprint arXiv:2603.12746},
  year={2026}
}

@inproceedings{tesch2026bedlam2,
  title={{BEDLAM}2.0: Synthetic humans and cameras in motion},
  author={Joachim Tesch and Giorgio Becherini and Prerana Achar and Anastasios Yiannakidis and Muhammed Kocabas and Priyanka Patel and Michael J. Black},
  booktitle={The Thirty-ninth Annual Conference on Neural Information Processing Systems Datasets and Benchmarks Track},
  year={2025}
}

@article{yi2019clevrer,
  title={Clevrer: Collision events for video representation and reasoning},
  author={Yi, Kexin and Gan, Chuang and Li, Yunzhu and Kohli, Pushmeet and Wu, Jiajun and Torralba, Antonio and Tenenbaum, Joshua B},
  journal={arXiv preprint arXiv:1910.01442},
  year={2019}
}

@inproceedings{liu2024grounding,
  title={Grounding dino: Marrying dino with grounded pre-training for open-set object detection},
  author={Liu, Shilong and Zeng, Zhaoyang and Ren, Tianhe and Li, Feng and Zhang, Hao and Yang, Jie and Jiang, Qing and Li, Chunyuan and Yang, Jianwei and Su, Hang and others},
  booktitle={European conference on computer vision},
  pages={38--55},
  year={2024},
  organization={Springer}
}

@inproceedings{carion2026sam,
  title={Sam 3: Segment anything with concepts},
  author={Carion, Nicolas and Gustafson, Laura and Hu, Yuan-Ting and Debnath, Shoubhik and Hu, Ronghang and Suris Coll-Vinent, Didac and Ryali, Chaitanya and Alwala, Kalyan Vasudev and Khedr, Haitham and Huang, Andrew and others},
  booktitle={International conference on learning representations},
  volume={2026},
  pages={138846--138923},
  year={2026}
}

@misc{gemmateam2026gemma4,
      title={Gemma 4 Technical Report},
      author={Gemma Team},
      year={2026},
      eprint={2607.02770},
      archivePrefix={arXiv},
      primaryClass={cs.CL},
      url={https://arxiv.org/abs/2607.02770},
}

@inproceedings{
    jia2026omnispatial,
    title={OmniSpatial: Towards Comprehensive Spatial Reasoning Benchmark for Vision Language Models},
    author={Mengdi Jia and Zekun Qi and Shaochen Zhang and Wenyao Zhang and XinQiang Yu and Jiawei He and He Wang and Li Yi},
    booktitle={The Fourteenth International Conference on Learning Representations},
    year={2026},
    url={https://openreview.net/forum?id=6nZKT2rL0H}
}

@misc{li2025viewspatialbenchevaluatingmultiperspectivespatial,
      title={ViewSpatial-Bench: Evaluating Multi-perspective Spatial Localization in Vision-Language Models}, 
      author={Dingming Li and Hongxing Li and Zixuan Wang and Yuchen Yan and Hang Zhang and Siqi Chen and Guiyang Hou and Shengpei Jiang and Wenqi Zhang and Yongliang Shen and Weiming Lu and Yueting Zhuang},
      year={2025},
      eprint={2505.21500},
      archivePrefix={arXiv},
      primaryClass={cs.CV},
      url={https://arxiv.org/abs/2505.21500}, 
}

@misc{qwen38,
    title = {{Qwen3.8-Max}: A New Bar for Coding and Cowork},
    url = {https://qwen.ai/blog?id=qwen3.8},
    author = {{Qwen Team}},
    month = {August},
    year = {2026}
}

@misc{qwen35blog,
    title = {Qwen3.5: Towards Native Multimodal Agents},
    url = {https://qwen.ai/blog?id=qwen3.5},
    author = {Qwen Team},
    month = {February},
    year = {2026}
}

@inproceedings{
    lin2026depth,
    title={Depth Anything 3: Recovering the Visual Space from Any Views},
    author={Haotong Lin and Sili Chen and Jun Hao Liew and Donny Y. Chen and Zhenyu Li and Yang Zhao and Sida Peng and Hengkai Guo and Xiaowei Zhou and Guang Shi and Jiashi Feng and Bingyi Kang},
    booktitle={The Fourteenth International Conference on Learning Representations},
    year={2026},
    url={https://openreview.net/forum?id=yirunib8l8}
}

@InProceedings{pmlr-v267-wang25er,
  title = 	 {Orient Anything: Learning Robust Object Orientation Estimation from Rendering 3{D} Models},
  author =       {Wang, Zehan and Zhang, Ziang and Pang, Tianyu and Du, Chao and Zhao, Hengshuang and Zhao, Zhou},
  booktitle = 	 {Proceedings of the 42nd International Conference on Machine Learning},
  pages = 	 {65556--65574},
  year = 	 {2025},
  editor = 	 {Singh, Aarti and Fazel, Maryam and Hsu, Daniel and Lacoste-Julien, Simon and Berkenkamp, Felix and Maharaj, Tegan and Wagstaff, Kiri and Zhu, Jerry},
  volume = 	 {267},
  series = 	 {Proceedings of Machine Learning Research},
  month = 	 {13--19 Jul},
  publisher =    {PMLR},
  url = 	 {https://proceedings.mlr.press/v267/wang25er.html}
}

@misc{bai2025qwen25vltechnicalreport,
      title={Qwen2.5-VL Technical Report}, 
      author={Shuai Bai and Keqin Chen and Xuejing Liu and Jialin Wang and Wenbin Ge and Sibo Song and Kai Dang and Peng Wang and Shijie Wang and Jun Tang and Humen Zhong and Yuanzhi Zhu and Mingkun Yang and Zhaohai Li and Jianqiang Wan and Pengfei Wang and Wei Ding and Zheren Fu and Yiheng Xu and Jiabo Ye and Xi Zhang and Tianbao Xie and Zesen Cheng and Hang Zhang and Zhibo Yang and Haiyang Xu and Junyang Lin},
      year={2025},
      eprint={2502.13923},
      archivePrefix={arXiv},
      primaryClass={cs.CV},
      url={https://arxiv.org/abs/2502.13923}, 
}

@misc{bai2025qwen3vltechnicalreport,
      title={Qwen3-VL Technical Report}, 
      author={Shuai Bai and Yuxuan Cai and Ruizhe Chen and Keqin Chen and Xionghui Chen and Zesen Cheng and Lianghao Deng and Wei Ding and Chang Gao and Chunjiang Ge and Wenbin Ge and Zhifang Guo and Qidong Huang and Jie Huang and Fei Huang and Binyuan Hui and Shutong Jiang and Zhaohai Li and Mingsheng Li and Mei Li and Kaixin Li and Zicheng Lin and Junyang Lin and Xuejing Liu and Jiawei Liu and Chenglong Liu and Yang Liu and Dayiheng Liu and Shixuan Liu and Dunjie Lu and Ruilin Luo and Chenxu Lv and Rui Men and Lingchen Meng and Xuancheng Ren and Xingzhang Ren and Sibo Song and Yuchong Sun and Jun Tang and Jianhong Tu and Jianqiang Wan and Peng Wang and Pengfei Wang and Qiuyue Wang and Yuxuan Wang and Tianbao Xie and Yiheng Xu and Haiyang Xu and Jin Xu and Zhibo Yang and Mingkun Yang and Jianxin Yang and An Yang and Bowen Yu and Fei Zhang and Hang Zhang and Xi Zhang and Bo Zheng and Humen Zhong and Jingren Zhou and Fan Zhou and Jing Zhou and Yuanzhi Zhu and Ke Zhu},
      year={2025},
      eprint={2511.21631},
      archivePrefix={arXiv},
      primaryClass={cs.CV},
      url={https://arxiv.org/abs/2511.21631}, 
}

@article{
zhang2025llavavideo,
title={{LL}a{VA}-Video: Video Instruction Tuning With Synthetic Data},
author={Yuanhan Zhang and Jinming Wu and Wei Li and Bo Li and Zejun MA and Ziwei Liu and Chunyuan Li},
journal={Transactions on Machine Learning Research},
issn={2835-8856},
year={2025},
url={https://openreview.net/forum?id=EElFGvt39K},
note={}
}

@InProceedings{Wang_2026_CVPR,
    author    = {Wang, Jianyuan and Chen, Minghao and Zhang, Shangzhan and Karaev, Nikita and Sch\"onberger, Johannes and Labatut, Patrick and Bojanowski, Piotr and Novotny, David and Vedaldi, Andrea and Rupprecht, Christian},
    title     = {VGGT-{$\Omega$}},
    booktitle = {Proceedings of the IEEE/CVF Conference on Computer Vision and Pattern Recognition (CVPR)},
    month     = {June},
    year      = {2026},
    pages     = {21486-21499}
}

@inproceedings{kwon2023efficient,
  title={Efficient Memory Management for Large Language Model Serving with PagedAttention},
  author={Woosuk Kwon and Zhuohan Li and Siyuan Zhuang and Ying Sheng and Lianmin Zheng and Cody Hao Yu and Joseph E. Gonzalez and Hao Zhang and Ion Stoica},
  booktitle={Proceedings of the ACM SIGOPS 29th Symposium on Operating Systems Principles},
  year={2023}
}

@article{Lee2025PerspectiveAwareRI,
  title={Perspective-Aware Reasoning in Vision-Language Models via Mental Imagery Simulation},
  author={Phillip Y. Lee and Jihyeon Je and Chanho Park and Leonidas J. Guibas and Mikaela Angelina Uy and Minhyuk Sung},
  journal={2025 IEEE/CVF International Conference on Computer Vision (ICCV)},
  year={2025},
  pages={9241-9251},
  url={https://api.semanticscholar.org/CorpusID:278032868}
}

@article{Wang2026AllocentricPD,
  title={Allocentric Perceiver: Disentangling Allocentric Reasoning from Egocentric Visual Priors via Frame Instantiation},
  author={Heng-Yi Wang and Rui-Qiang Zhang and Chang Liu and Guan-Jie Wang and Ze-Hua Ma and Han Fang and Wei-Ming Zhang},
  journal={ArXiv},
  year={2026},
  volume={abs/2602.05789},
  url={https://api.semanticscholar.org/CorpusID:285304185}
}

@article{Sohn2025SNOWSS,
  title={SNOW: Spatio-Temporal Scene Understanding with World Knowledge for Open-World Embodied Reasoning},
  author={Tin Stribor Sohn and Maximilian Dillitzer and Jason J. Corso and Eric Sax},
  journal={ArXiv},
  year={2025},
  volume={abs/2512.16461},
  url={https://api.semanticscholar.org/CorpusID:283934037}
}

@article{Gupta2022VisualPC,
  title={Visual Programming: Compositional visual reasoning without training},
  author={Tanmay Gupta and Aniruddha Kembhavi},
  journal={2023 IEEE/CVF Conference on Computer Vision and Pattern Recognition (CVPR)},
  year={2022},
  pages={14953-14962},
  url={https://api.semanticscholar.org/CorpusID:253734854}
}

@article{Suris2023ViperGPTVI,
  title={ViperGPT: Visual Inference via Python Execution for Reasoning},
  author={D'idac Sur'is and Sachit Menon and Carl Vondrick},
  journal={2023 IEEE/CVF International Conference on Computer Vision (ICCV)},
  year={2023},
  pages={11854-11864},
  url={https://api.semanticscholar.org/CorpusID:257505358}
}

@inproceedings{Li2026SpatialOPSDSS,
  title={SpatialOPSD: Self-Distilling Spatial Intelligence from Verified Coding Agent Traces},
  author={Rong-Xue Li and Meng-Shi Yang and Yi-Ru Mao and Yong-Liang Tao and Lu-Lu Hu and Bin Yang and Zhao Xu and Wei-Hua Luo and Bo-Wen Xu},
  year={2026},
  url={https://api.semanticscholar.org/CorpusID:292733411}
}

@article{Wang2024ExecutableCA,
  title={Executable Code Actions Elicit Better LLM Agents},
  author={Xingyao Wang and Yangyi Chen and Lifan Yuan and Yi-Zhe Zhang and Yun-Zhu Li and Hao Peng and Heng Ji},
  journal={ArXiv},
  year={2024},
  volume={abs/2402.01030},
  url={https://api.semanticscholar.org/CorpusID:267406155}
}

@inproceedings{Li2026DistillingR3,
  title={Distilling Routed 3D Privilege for Spatial Reasoning in Vision-Language Models},
  author={Hong-Xing Li and Yi-Xin Li and Ding-Ming Li and Zi-Xuan Wang and Yuchen Yan and Wenqi Zhang and Weiming Lu and Yong-Liang Shen},
  year={2026},
  url={https://api.semanticscholar.org/CorpusID:292738428}
}

@InProceedings{Zhou_2026_CVPR,
    author    = {Zhou, Shengchao and Chen, Yuxin and Ge, Yuying and Huang, Wei and Lin, Jiehong and Shan, Ying and Qi, Xiaojuan},
    title     = {Learning to Reason in 4D: Dynamic Spatial Understanding for Vision Language Models},
    booktitle = {Proceedings of the IEEE/CVF Conference on Computer Vision and Pattern Recognition (CVPR)},
    month     = {June},
    year      = {2026},
    pages     = {9637-9646}
}

@misc{qwen36_35b_a3b,
    title = {{Qwen3.6-35B-A3B}: Agentic Coding Power, Now Open to All},
    url = {https://qwen.ai/blog?id=qwen3.6-35b-a3b},
    author = {{Qwen Team}},
    month = {April},
    year = {2026}
}

@misc{diffusiongemmateam2026diffusiongemmatechnicalreport,
      title={DiffusionGemma Technical Report}, 
      author={DiffusionGemma Team and Adrien Ali Taïga and James Assiene and Daniele Calandriello and Rahma Chaabouni and João Gante and Tamara von Glehn and Nate Keating and Chris Knutsen and Martin Kukla and Tianlin Liu and Ivan Lobov and Ofir Nabati and João Gabriel Oliveira and Nicolas Perez-Nieves and Nastasia Prutianova and Bobak Shahriari and Jean Tarbouriech and Pavel Tyletski and Çağlar Ünlü and Cindy Wu and Glenn Cameron and Jerome Connor and Sertan Girgin and Maarten Grootendorst and Alon Levkovitch and Eliya Nachmani and Omar Sanseviero and Piotr Stanczyk and Quentin Berthet and Andrew Campbell and Clément Crepy and Valentin De Bortoli and Arnaud Doucet and Romuald Elie and Alexandre Galashov and Klaus Greff and Alexis Jacq and David Ruhe and Yu-Han Wu and Sebastian Flennerhag and Brendan O'Donoghue and George Scrivener and Shantanu Thakoor},
      year={2026},
      eprint={2608.00146},
      archivePrefix={arXiv},
      primaryClass={cs.CL},
      url={https://arxiv.org/abs/2608.00146}, 
}
}
\clearpage
\appendix
\setcounter{page}{1}
\maketitlesupplementary

\newcommand{\tocsec}[2]{\vspace{3pt}\noindent\hyperref[#1]{\textbf{\ref*{#1}.\enspace #2}}\dotfill\pageref{#1}\par}
\newcommand{\tocsub}[2]{\noindent\hspace{1.5em}\hyperref[#1]{\ref*{#1}.\enspace #2}\dotfill\pageref{#1}\par}
\noindent\textbf{\large Contents}\par\vspace{4pt}
\tocsec{sec:suppl_protocol}{Evaluation Protocol}
\tocsub{sec:suppl_a_sets}{Question Sets and Scoring}
\tocsub{sec:suppl_baselines}{Baseline Evaluation Details}
\tocsec{sec:suppl_additional}{Additional Results}
\tocsub{sec:suppl_b_proprietary}{Proprietary VLM}
\tocsub{sec:suppl_b_size}{Model Size for Selection and Answering}
\tocsub{sec:suppl_b_recon}{Reconstruction Tool}
\tocsub{sec:suppl_b_family}{Model Families and Sizes}
\tocsub{sec:suppl_b_answers}{Number of Parallel Answers}
\tocsec{sec:suppl_implementation}{Implementation Details}
\tocsec{sec:suppl_prompts}{Prompts}
\tocsec{sec:suppl_bench}{\benchname Benchmark}
\tocsub{sec:suppl_bench_overview}{Overview}
\tocsub{sec:suppl_bench_construction}{Construction Details}
\tocsub{sec:suppl_bench_examples}{Examples and Qualitative Comparison}
\tocsec{sec:suppl_limitations}{Limitations and Broader Impact}
\clearpage

\section{Evaluation Protocol}
\label{sec:suppl_protocol}
\subsection{Question Sets and Scoring}  %
\label{sec:suppl_a_sets}
\paragrapht{Question sets.}
For each of the seven benchmarks, we evaluate a randomly chosen subset of 400 questions drawn with a fixed seed (42); the same subset is reproduced by running our code with the same seed.
Tables~\ref{tab:suppl_gpt6sol} and~\ref{tab:suppl_vggt_omega} use the first 100 questions of each subset (700 questions in total).
\benchname is evaluated on all of its 560 questions.
We will release our code and \benchname.  %

\paragrapht{Scoring.}
We apply the same per-question scoring to all benchmarks, following the evaluator of each benchmark.
Multiple-choice questions receive a score of 1 when the predicted option matches the reference and 0 otherwise.
Numerical questions, which occur only in OSI-Bench (271 of its 400 questions), are scored with the mean relative accuracy (MRA)~\cite{yang2024think} over the thresholds $0.50, 0.55, \ldots, 0.95$.
The reported number of each benchmark is the unweighted mean of its per-question scores, and Avg.\ is the unweighted mean over the seven benchmarks.
A question without a parsable answer is scored as zero, and no question is removed.

\paragrapht{Statistical testing.}
We compare two settings with the exact McNemar test on paired questions, counting a numerical answer as correct only with full credit.

\subsection{Baseline Evaluation Details}
\label{sec:suppl_baselines}
All baselines in Table~\ref{tab:relwork_comparison} are evaluated on the same 400 questions per benchmark with their official checkpoints and, unless stated below, their official inference code and default settings, and are scored with the same answer extraction as our agent.

\paragrapht{Think3D.}
Think3D~\cite{zhang2026think3dthinkingspacespatial} is trained on MindCube questions: 189 of our 400 MindCube questions appear verbatim in its training set. We therefore exclude its MindCube result from the ranking and from its average.

\paragrapht{DynThinker.}
The training split of MindCube is included in the training data of DynThinker~\cite{cao2026dynthinkerunifyingstatic3d}. As for Think3D, we exclude its MindCube result from the ranking and from its average.

\paragrapht{MSSR.}
Since the official prompts and answer parser of MSSR~\cite{guo2026pursuing} accept only option letters, we add a numerical answer format for the 271 numerical questions of OSI-Bench.

\section{Additional Results}
\label{sec:suppl_additional}

\subsection{Proprietary VLM}
\label{sec:suppl_b_proprietary}
Table~\ref{tab:suppl_gpt6sol} uses a proprietary VLM, \texttt{gpt-6-sol}, with thinking disabled. \method raises the average accuracy of the base model from 51.8\% to 59.3\%. SpatialClaw is 5.1 points higher in average accuracy than \method, whereas \method uses 79\% fewer input tokens and 93\% fewer output tokens per question and is therefore far more efficient.
\par\vspace{6pt}\noindent\begin{minipage}{\linewidth}\makeatletter\def\@captype{table}\makeatother
\centering
\caption{
\textbf{Results with a proprietary VLM.}
Accuracy (\%) with \texttt{gpt-6-sol} on 100 sampled questions of each benchmark.
Tokens are the mean input and output tokens per question.
}
\label{tab:suppl_gpt6sol}
\small
\setlength{\tabcolsep}{4pt}
\resizebox{\linewidth}{!}{
\begin{tabular}{l cccc ccc | c | rr}
\toprule
\multirow{2}{*}{Method} & \multicolumn{4}{c}{Spatio-temporal} & \multicolumn{3}{c|}{Spatial} & \multirow{2}{*}{Avg.} & \multicolumn{2}{c}{Tokens} \\
\cmidrule(lr){2-5} \cmidrule(lr){6-8} \cmidrule(lr){10-11}
 & DSI & OSI & M.V. & V4D & M.C. & O.S. & V.S. & & Input & Output \\
\midrule
Base model & \tthird 56.0 & \tthird 36.6 & \tthird 29.0 & \tthird 79.0 & \tthird 52.0 & \tthird 56.0 & \tsecond 54.0 & \tthird 51.8 & 8.4K & 19 \\
SpatialClaw & \tfirst 75.0 & \tfirst 46.5 & \tfirst 54.0 & \tsecond 81.0 & \tfirst 76.0 & \tfirst 60.0 & \tfirst 58.0 & \tfirst 64.4 & 319.0K & 2{,}928 \\
\midrule
\textbf{Ours} & \tsecond 70.0 & \tsecond 41.1 & \tsecond 38.0 & \tfirst 83.0 & \tsecond 74.0 & \tsecond 59.0 & \tthird 50.0 & \tsecond 59.3 & 67.8K & 197 \\
\bottomrule
\end{tabular}}
\end{minipage}\par\vspace{8pt}

\subsection{Model Size for Selection and Answering}
\label{sec:suppl_b_size}
Table~\ref{tab:suppl_role_swap} uses VLMs of different sizes for the selection and for the answering. The size of the model used for the answering affects the accuracy more than that of the model used for the selection. A 27B model for the answering raises the average from 52.8\% to 58.2\% ($p{<}10^{-9}$, exact McNemar test), whereas a 27B model for the selection gives 53.6\% ($p{=}0.42$).
\par\vspace{6pt}\noindent\begin{minipage}{\linewidth}\makeatletter\def\@captype{table}\makeatother
\centering
\caption{
\textbf{Model size for selection and for answering.}
Accuracy (\%) of \method when the selection and the answering use Qwen3.5-4B (4B) or Qwen3.8-27B (27B).
}
\label{tab:suppl_role_swap}
\small
\setlength{\tabcolsep}{3pt}
\resizebox{\linewidth}{!}{
\begin{tabular}{cc cccc ccc | c}
\toprule
\multirow{2}{*}{Selection} & \multirow{2}{*}{Answering} & \multicolumn{4}{c}{Spatio-temporal} & \multicolumn{3}{c|}{Spatial} & \multirow{2}{*}{Avg.} \\
\cmidrule(lr){3-6} \cmidrule(lr){7-9}
 & & DSI & OSI & M.V. & V4D & M.C. & O.S. & V.S. & \\
\midrule
4B & 4B & \tthird 59.0 & 39.1 & \tthird 35.0 & 69.3 & \tthird 61.3 & 53.8 & 52.5 & 52.8 \\
27B & 4B & 58.0 & \tthird 40.3 & 34.0 & \tthird 70.5 & 60.5 & \tthird 56.8 & \tthird 55.5 & \tthird 53.6 \\
4B & 27B & \tsecond 59.5 & \tfirst 42.4 & \tsecond 39.8 & \tsecond 76.8 & \tsecond 71.5 & \tfirst 60.0 & \tsecond 57.3 & \tsecond 58.2 \\
27B & 27B & \tfirst 60.8 & \tsecond 42.0 & \tfirst 41.3 & \tfirst 77.8 & \tfirst 72.5 & \tsecond 59.3 & \tfirst 58.3 & \tfirst 58.8 \\
\bottomrule
\end{tabular}}
\end{minipage}\par\vspace{8pt}

\subsection{Reconstruction Tool}
\label{sec:suppl_b_recon}
Table~\ref{tab:suppl_vggt_omega} compares two reconstruction tools, Depth Anything~3~\cite{lin2026depth}, which predicts metric scale, and VGGT-$\Omega$~\cite{Wang_2026_CVPR}, which does not. The average accuracy is similar, with no significant difference on the non-numerical questions for any backbone (exact McNemar test, $p{\geq}0.17$), and Depth Anything~3 is more accurate on OSI-Bench, whose questions ask for metric quantities.
\par\vspace{6pt}\noindent\begin{minipage}{\linewidth}\makeatletter\def\@captype{table}\makeatother
\centering
\caption{
\textbf{Replacing the reconstruction model.}
Accuracy (\%) of \method with Depth Anything~3 (DA3), which predicts metric scale, and with VGGT-$\Omega$, on 100 sampled questions of each benchmark.
}
\label{tab:suppl_vggt_omega}
\small
\setlength{\tabcolsep}{4pt}
\resizebox{\linewidth}{!}{
\begin{tabular}{ll cccc ccc | c}
\toprule
\multirow{2}{*}{Backbone} & \multirow{2}{*}{Reconstruction} & \multicolumn{4}{c}{Spatio-temporal} & \multicolumn{3}{c|}{Spatial} & \multirow{2}{*}{Avg.} \\
\cmidrule(lr){3-6} \cmidrule(lr){7-9}
 & & DSI & OSI & M.V. & V4D & M.C. & O.S. & V.S. & \\
\midrule
\multirow{2}{*}{Qwen3.5-0.8B} & DA3 & \tsecond 32.0 & \tfirst 26.2 & \tsecond 21.0 & \tsecond 49.0 & \tfirst 44.0 & \tfirst 39.0 & \tsecond 33.0 & \tsecond 34.9 \\
 & VGGT-$\Omega$ & \tfirst 43.0 & \tsecond 13.6 & \tfirst 31.0 & \tfirst 53.0 & \tsecond 40.0 & \tsecond 35.0 & \tfirst 37.0 & \tfirst 36.1 \\
\midrule
\multirow{2}{*}{Qwen3.5-2B} & DA3 & \tsecond 45.0 & \tfirst 31.3 & \tsecond 26.0 & \tsecond 48.0 & \tfirst 45.0 & \tfirst 53.0 & \tsecond 41.0 & \tfirst 41.3 \\
 & VGGT-$\Omega$ & \tfirst 51.0 & \tsecond 15.7 & \tfirst 27.0 & \tfirst 57.0 & \tsecond 44.0 & \tsecond 44.0 & \tfirst 44.0 & \tsecond 40.4 \\
\midrule
\multirow{2}{*}{Qwen3.5-4B} & DA3 & \tsecond 54.0 & \tfirst 32.8 & \tfirst 37.0 & \tsecond 65.0 & \tsecond 53.0 & \tfirst 58.0 & \tsecond 55.0 & \tfirst 50.7 \\
 & VGGT-$\Omega$ & \tfirst 60.0 & \tsecond 15.3 & \tsecond 34.0 & \tfirst 72.0 & \tfirst 54.0 & \tsecond 57.0 & \tfirst 59.0 & \tsecond 50.2 \\
\midrule
\multirow{2}{*}{Gemma 4 E4B} & DA3 & \tfirst 57.0 & \tfirst 26.6 & \tfirst 35.0 & \tfirst 56.0 & \tsecond 54.0 & \tsecond 50.0 & \tfirst 59.0 & \tfirst 48.2 \\
 & VGGT-$\Omega$ & \tsecond 53.0 & \tsecond 19.6 & \tfirst 35.0 & \tfirst 56.0 & \tfirst 56.0 & \tfirst 52.0 & \tsecond 56.0 & \tsecond 46.8 \\
\bottomrule
\end{tabular}}
\end{minipage}\par\vspace{8pt}

\providecolor{gainup}{HTML}{3F6FA6}\providecolor{gaindown}{HTML}{C62828}
\providecommand{\annup}[1]{{\scriptsize\textcolor{gainup}{(#1)}}}
\providecommand{\anndown}[1]{{\scriptsize\textcolor{gaindown}{(#1)}}}
\providecommand{\annzero}[1]{{\scriptsize\textcolor{gray}{(#1)}}}
\begin{table*}[t]
\centering
\caption{
\textbf{Results with other model families and sizes.}
Accuracy (\%) of each model without tools (Base model), with SpatialClaw, and with \method. Numbers in parentheses give the change of \method from the base model.
}
\label{tab:suppl_model_family}
\small
\setlength{\tabcolsep}{4pt}
\resizebox{\linewidth}{!}{
\begin{tabular}{ll cccc ccc | c}
\toprule
\multirow{2}{*}{Model} & \multirow{2}{*}{Method} & \multicolumn{4}{c}{Spatio-temporal} & \multicolumn{3}{c|}{Spatial} & \multirow{2}{*}{Avg.} \\
\cmidrule(lr){3-6} \cmidrule(lr){7-9}
 & & DSI & OSI & M.V. & V4D & M.C. & O.S. & V.S. & \\
\midrule
\multirow{3}{*}{\begin{tabular}[c]{@{}l@{}}Qwen3.5-9B\\{\scriptsize \cite{qwen35blog}}\end{tabular}}
  & Base model & \tthird 43.5 & \tthird 33.9 & \tsecond 31.5 & \tsecond 64.8 & \tthird 38.8 & \tthird 50.3 & \tthird 49.3 & \tthird 44.6 \\
  & SpatialClaw~\cite{cho2026spatialclaw} & \tsecond 56.8 & \tfirst 39.9 & \tthird 30.5 & \tthird 60.5 & \tfirst 61.5 & \tsecond 52.0 & \tsecond 53.0 & \tsecond 50.6 \\
  & \textbf{Ours} & \tfirst 59.8 \annup{+16.3} & \tsecond 37.2 \annup{+3.3} & \tfirst 35.3 \annup{+3.8} & \tfirst 74.8 \annup{+10.0} & \tsecond 58.8 \annup{+20.0} & \tfirst 55.0 \annup{+4.7} & \tfirst 55.0 \annup{+5.7} & \tfirst 53.7 \annup{+9.1} \\
\midrule
\multirow{3}{*}{\begin{tabular}[c]{@{}l@{}}Qwen3.6-35B-A3B\\{\scriptsize ~\cite{qwen36_35b_a3b}}\end{tabular}}
  & Base model & \tthird 45.8 & \tthird 35.7 & \tsecond 31.5 & \tthird 66.5 & \tthird 36.5 & \tthird 50.8 & \tthird 50.0 & \tthird 45.2 \\
  & SpatialClaw~\cite{cho2026spatialclaw} & \tfirst 62.3 & \tfirst 37.5 & \tthird 31.0 & \tsecond 68.5 & \tfirst 67.0 & \tsecond 56.5 & \tfirst 54.5 & \tsecond 53.9 \\
  & \textbf{Ours} & \tsecond 59.8 \annup{+14.0} & \tsecond 36.0 \annup{+0.3} & \tfirst 37.0 \annup{+5.5} & \tfirst 75.5 \annup{+9.0} & \tsecond 59.3 \annup{+22.8} & \tfirst 58.0 \annup{+7.2} & \tsecond 54.3 \annup{+4.3} & \tfirst 54.2 \annup{+9.0} \\
\midrule
\multirow{3}{*}{\begin{tabular}[c]{@{}l@{}}Gemma 4 26B-A4B\\{\scriptsize \cite{gemmateam2026gemma4}}\end{tabular}}
  & Base model & \tthird 41.0 & \tthird 20.9 & \tthird 29.8 & \tsecond 58.3 & \tthird 44.3 & \tthird 53.0 & \tthird 47.8 & \tthird 42.1 \\
  & SpatialClaw~\cite{cho2026spatialclaw} & \tsecond 58.3 & \tfirst 36.4 & \tfirst 33.8 & \tthird 50.0 & \tfirst 63.5 & \tsecond 55.0 & \tfirst 52.8 & \tsecond 49.9 \\
  & \textbf{Ours} & \tfirst 59.3 \annup{+18.3} & \tsecond 33.0 \annup{+12.1} & \tfirst 33.8 \annup{+4.0} & \tfirst 68.3 \annup{+10.0} & \tsecond 60.0 \annup{+15.7} & \tfirst 59.0 \annup{+6.0} & \tsecond 51.3 \annup{+3.5} & \tfirst 52.1 \annup{+10.0} \\
\midrule
\multirow{3}{*}{\begin{tabular}[c]{@{}l@{}}Gemma 4 31B\\{\scriptsize \cite{gemmateam2026gemma4}}\end{tabular}}
  & Base model & \tthird 45.0 & \tthird 29.6 & \tthird 37.5 & \tsecond 68.3 & \tthird 50.3 & \tsecond 56.3 & \tthird 49.8 & \tthird 48.1 \\
  & SpatialClaw~\cite{cho2026spatialclaw} & \tfirst 63.5 & \tsecond 36.9 & \tsecond 39.3 & \tsecond 68.3 & \tfirst 75.8 & \tfirst 60.3 & \tfirst 55.8 & \tfirst 57.1 \\
  & \textbf{Ours} & \tsecond 62.3 \annup{+17.3} & \tfirst 38.7 \annup{+9.1} & \tfirst 40.5 \annup{+3.0} & \tfirst 78.3 \annup{+10.0} & \tsecond 70.3 \annup{+20.0} & \tthird 55.0 \anndown{$-$1.3} & \tsecond 51.0 \annup{+1.2} & \tsecond 56.6 \annup{+8.5} \\
\midrule
\multirow{3}{*}{\begin{tabular}[c]{@{}l@{}}DiffusionGemma 26B-A4B\\{\scriptsize ~\cite{diffusiongemmateam2026diffusiongemmatechnicalreport}}\end{tabular}}
  & Base model & \tthird 34.8 & \tthird 24.3 & \tthird 27.8 & \tsecond 54.8 & \tthird 38.0 & \tthird 50.0 & \tsecond 48.3 & \tthird 39.7 \\
  & SpatialClaw~\cite{cho2026spatialclaw} & \tsecond 47.3 & \tsecond 31.1 & \tsecond 31.8 & \tthird 50.0 & \tsecond 47.5 & \tsecond 50.5 & \tthird 44.0 & \tsecond 43.2 \\
  & \textbf{Ours} & \tfirst 61.0 \annup{+26.2} & \tfirst 34.8 \annup{+10.5} & \tfirst 34.3 \annup{+6.5} & \tfirst 66.0 \annup{+11.2} & \tfirst 55.3 \annup{+17.3} & \tfirst 58.0 \annup{+8.0} & \tfirst 52.0 \annup{+3.7} & \tfirst 51.6 \annup{+11.9} \\
\bottomrule
\end{tabular}}
\end{table*}
\begin{table*}[t]
\centering
\caption{
\textbf{Number of parallel answers, per benchmark.}
Accuracy (\%) on the same 400 questions per benchmark as Table~\ref{tab:relwork_comparison}, for the backbones of Table~\ref{tab:ensemble_verify}.
$n$ is the number of answers sampled in parallel, whose majority vote is the final answer.
Colors rank the rows of each backbone separately.
}
\label{tab:suppl_ensemble_perbench}
\setnumcolw{MMSI-Video}{OmniSpatial}{ViewSpatial}
\resizebox{\linewidth}{!}{
\begin{tabular}{l c *{7}{N{\numcolw}} c}
\toprule
\multirow{2}{*}{Backbone} & \multirow{2}{*}{$n$}
& \multicolumn{4}{c}{Spatio-temporal Reasoning} & \multicolumn{3}{c}{Spatial Reasoning} & \multirow{2}{*}{Avg.} \\
\cmidrule(lr){3-6} \cmidrule(lr){7-9}
& & DSI & OSI & MMSI-Video & VLM4D & MindCube & OmniSpatial & ViewSpatial & \\
\midrule
\multirow{5}{*}{Qwen3.5-0.8B} & 1 & 30.5 & 23.9 & 16.3 & 41.0 & 39.3 & 37.3 & 36.5 & 32.1 \\
 & 3 & \tsecond 32.5 & 26.6 & 16.3 & 46.0 & \tthird 42.8 & 40.5 & \tfirst 40.0 & 34.9 \\
 & 5 & \tsecond 32.5 & \tthird 27.6 & \tthird 20.3 & \tthird 46.5 & 41.3 & \tsecond 41.5 & \tthird 39.3 & \tthird 35.6 \\
 & 7 & \tthird 31.5 & \tsecond 27.7 & \tsecond 20.8 & \tfirst 49.8 & \tfirst 46.0 & \tthird 41.0 & 38.3 & \tsecond 36.4 \\
 & 9 & \tfirst 33.3 & \tfirst 28.8 & \tfirst 23.0 & \tsecond 49.5 & \tsecond 45.0 & \tfirst 42.0 & \tsecond 39.8 & \tfirst 37.3 \\
\midrule
\multirow{5}{*}{Qwen3.5-2B} & 1 & 37.5 & 27.3 & 23.5 & 50.5 & 43.3 & 45.5 & 41.3 & 38.4 \\
 & 3 & \tthird 42.3 & 31.3 & \tthird 24.5 & 54.8 & \tfirst 46.3 & 48.3 & \tthird 42.0 & 41.3 \\
 & 5 & \tsecond 43.3 & \tthird 32.0 & \tsecond 26.3 & \tthird 55.8 & \tthird 44.0 & \tsecond 49.0 & \tfirst 44.0 & \tthird 42.0 \\
 & 7 & 42.0 & \tfirst 32.2 & \tfirst 26.5 & \tsecond 58.0 & \tthird 44.0 & \tthird 48.5 & \tfirst 44.0 & \tsecond 42.2 \\
 & 9 & \tfirst 44.5 & \tsecond 32.1 & \tsecond 26.3 & \tfirst 59.5 & \tsecond 46.0 & \tfirst 50.3 & \tsecond 43.8 & \tfirst 43.2 \\
\midrule
\multirow{5}{*}{Qwen3.5-4B} & 1 & 57.5 & 37.0 & 29.3 & 67.0 & 59.0 & 51.0 & 51.8 & 50.4 \\
 & 3 & 58.0 & 37.5 & 32.0 & 68.5 & 60.5 & \tthird 52.0 & \tfirst 54.0 & 51.8 \\
 & 5 & \tsecond 59.0 & \tsecond 39.1 & \tfirst 35.0 & \tthird 69.3 & \tthird 61.3 & \tfirst 53.8 & \tsecond 52.5 & \tsecond 52.8 \\
 & 7 & \tthird 58.3 & \tfirst 40.4 & \tthird 32.3 & \tsecond 70.8 & \tfirst 63.3 & \tsecond 53.3 & \tsecond 52.5 & \tfirst 52.9 \\
 & 9 & \tfirst 59.8 & \tthird 38.9 & \tsecond 33.8 & \tfirst 71.0 & \tsecond 62.5 & 51.3 & \tthird 52.0 & \tthird 52.7 \\
\midrule
\multirow{5}{*}{Gemma 4 E4B} & 1 & 53.3 & 32.2 & 27.8 & \tsecond 63.3 & 55.8 & 44.8 & \tthird 48.8 & 46.5 \\
 & 3 & \tthird 55.8 & \tfirst 33.6 & \tsecond 29.3 & 62.3 & \tfirst 58.3 & 47.0 & 48.3 & \tthird 47.8 \\
 & 5 & \tsecond 56.5 & \tthird 33.0 & 28.8 & \tfirst 64.5 & \tsecond 56.5 & \tthird 47.8 & \tfirst 50.3 & \tsecond 48.2 \\
 & 7 & \tsecond 56.5 & \tthird 33.0 & \tfirst 30.0 & \tthird 63.0 & \tthird 56.0 & \tsecond 49.5 & \tsecond 49.0 & \tsecond 48.2 \\
 & 9 & \tfirst 57.3 & \tsecond 33.1 & \tthird 29.0 & \tsecond 63.3 & \tthird 56.0 & \tfirst 49.8 & \tfirst 50.3 & \tfirst 48.4 \\
\bottomrule
\end{tabular}}
\end{table*}
\subsection{Model Families and Sizes}
\label{sec:suppl_b_family}
Table~\ref{tab:suppl_model_family} compares \method with SpatialClaw and with the base model for other model families and sizes.

\subsection{Number of Parallel Answers}
\label{sec:suppl_b_answers}
Table~\ref{tab:suppl_ensemble_perbench} reports the effect of the number of parallel answers on each benchmark.

\section{Implementation Details}
\label{sec:suppl_implementation}
\paragrapht{Models and sampling.}
All language models are served with vLLM from their official weights, with FP8 weights and an FP8 KV cache, except Gemma~4 E4B, which is served in BF16.
Thinking is disabled, and every call of the Qwen models and of Gemma~4 E4B uses a temperature of 0.7, top-$p$ of 0.8, top-$k$ of 20, and a presence penalty of 1.5, for \method and for its base models.
Gemma~4 26B-A4B, Gemma~4 31B, and DiffusionGemma use the sampling recommended in their model cards.  %

\paragrapht{Inputs.}
We sample $T{=}32$ frames uniformly from each video and resize them so that the longer side is at most 768 pixels.
For the image benchmarks, the input images are treated as the frames of one sequence, and the frame index is used as the time.

\paragrapht{Selection.}
The selection is generated at most three times: if its output cannot be parsed or if an object is not detected in any of its keyframes, the model receives this as feedback and answers again.

\paragrapht{Reconstruction.}
We use the DA3Nested-Giant-Large-1.1 model of Depth Anything~3, which predicts geometry at metric scale.
The world frame is aligned with gravity: the up direction $\mathbf{u}$ is the normal of the ground plane, which is fitted to the reconstructed points of the ground, or the downward direction of the camera when no ground is found.

\paragrapht{Segmentation and tracking.}
The track of each object starts from its highest-scoring detection, which is given to SAM3~\cite{carion2026sam} as a point prompt inside the detected mask.

\paragrapht{Object position.}
In Eq.~\eqref{eq:position}, the confidence threshold is $\gamma{=}0.3$, and the median is taken separately for each coordinate.
An object whose mask covers fewer than 16 pixels in a frame is reported as not visible in that frame.  %

\paragrapht{Viewpoint-centered coordinates.}
For an object, the facing direction of Eq.~\eqref{eq:facing} is estimated with Orient Anything~\cite{pmlr-v267-wang25er} from the masked object in frame $k$, provided that its mask covers at least 400 pixels.

\paragrapht{Text format.}
The first and last frames are written in full, and the remaining frames are written as one line each at the smallest uniform stride for which the text of a video fits within 3{,}500 characters.
On the 2{,}800 questions of the main Qwen3.5-4B run, a text graph has 2{,}289 characters on average (median 2{,}481).

\paragrapht{System configuration.}
We run our experiments on NVIDIA B200 GPUs.
The language models are served with vLLM~\cite{kwon2023efficient}~0.32 (0.31 for Gemma~4 E4B) through an OpenAI-compatible interface with prefix caching.
Apart from regenerated selections, \method calls the VLM twice per question, once for the selection and once for the answering, and no code written by the model is executed.
All latencies are measured on an NVIDIA H100 GPU.

\providecommand{\promptfont}{\ifXeTeX\fontspec{Inconsolatazi4-Regular.otf}\else\fontfamily{zi4}\selectfont\fi}
\section{Prompts}
\label{sec:suppl_prompts}
Figure~\ref{tab:suppl_prompt_selection} gives the prompt of the selection, and Figure~\ref{tab:suppl_prompt_answering} the prompt of the answering, which is the chain-of-thought prompt of the base model with the text graph added to the user message.
For OSI-Bench, the user message also carries the benchmark's own answer instruction, which asks for a single number on numerical questions. The base model receives the same instruction.
\newpage  %
\par\vspace{6pt}\noindent\begin{minipage}{\linewidth}\makeatletter\def\@captype{figure}\makeatother
\centering
\caption{
\textbf{Selection prompt.}
Given the question and 32 frames, the VLM selects the objects, their keyframes, and the reference view.
}
\label{tab:suppl_prompt_selection}
\colorbox{gray!12}{\begin{minipage}{\dimexpr\linewidth-2\fboxsep\relax}\promptfont\scriptsize\raggedright\setlength{\parskip}{0pt}
\par\noindent\hangindent=2em\hangafter=1 Read the question and look at the video. Fill in 2 fields of one JSON object.
\par\vspace{0.45\baselineskip}
\par\noindent\hangindent=2em\hangafter=1 1. "objects": the physical objects the question asks about, including objects used as a spatial reference. Write each name as a short noun phrase of 1-3 words with at most one color or material word. After each name, write the numbers of the 1 to 4 images that show that object most clearly. At most 4 objects. Use \{\} if the question is only about the camera.
\par\noindent\hangindent=2em\hangafter=1 2. "view": whose viewpoint the question takes. Write "camera", or copy one name from "objects" when the question takes that object's viewpoint.
\par\vspace{0.45\baselineskip}
\par\noindent\hangindent=2em\hangafter=1 The images are labeled Frame 0 to Frame 31. Use only these numbers.
\par\vspace{0.45\baselineskip}
\par\noindent\hangindent=2em\hangafter=1 Do not answer the question.
\par\vspace{0.45\baselineskip}
\par\noindent\hangindent=2em\hangafter=1 Examples:
\par\noindent\hangindent=2em\hangafter=1 Question: Is the yellow ball to the left of the wooden desk?
\par\noindent\hangindent=2em\hangafter=1 \{"objects":\{"yellow ball":[3,17],"wooden desk":[5]\},"view":"camera"\}
\par\noindent\hangindent=2em\hangafter=1 Question: From the red car's point of view, where is the pillow?
\par\noindent\hangindent=2em\hangafter=1 \{"objects":\{"red car":[2,9,15,28],"pillow":[10]\},"view":"red car"\}
\par\noindent\hangindent=2em\hangafter=1 Question: How far is the white sofa from the camera?
\par\noindent\hangindent=2em\hangafter=1 \{"objects":\{"white sofa":[11]\},"view":"camera"\}
\par\noindent\hangindent=2em\hangafter=1 Question: Did the camera turn left or right?
\par\noindent\hangindent=2em\hangafter=1 \{"objects":\{\},"view":"camera"\}
\par\vspace{0.45\baselineskip}
\par\noindent\hangindent=2em\hangafter=1 Return only the JSON object on one line.
\end{minipage}}
\end{minipage}\par\vspace{8pt}

\par\vspace{6pt}\noindent\begin{minipage}{\linewidth}\makeatletter\def\@captype{figure}\makeatother
\centering
\caption{
\textbf{Answering prompt.}
The system prompt of the answering, which is also the prompt of the base model.
}
\label{tab:suppl_prompt_answering}
\colorbox{gray!12}{\begin{minipage}{\dimexpr\linewidth-2\fboxsep\relax}\promptfont\scriptsize\raggedright\setlength{\parskip}{0pt}
\par\noindent\hangindent=2em\hangafter=1 You are an expert visual spatial reasoning assistant.
\par\vspace{0.45\baselineskip}
\par\noindent\hangindent=2em\hangafter=1 You will be given one or more images (video frames) and a multiple-choice question about spatial relationships, motion, geometry, or scene understanding.
\par\vspace{0.45\baselineskip}
\par\noindent\hangindent=2em\hangafter=1 **Instructions:**
\par\noindent\hangindent=2em\hangafter=1 1. Carefully examine ALL provided images.
\par\noindent\hangindent=2em\hangafter=1 2. Reason step-by-step about the spatial relationships, motion, distances, orientations, or other relevant aspects.
\par\noindent\hangindent=2em\hangafter=1 3. After your reasoning, output your final answer as a single uppercase letter inside \textbackslash{}boxed\{\}, e.g. \textbackslash{}boxed\{A\}.
\par\vspace{0.45\baselineskip}
\par\noindent\hangindent=2em\hangafter=1 Important:
\par\noindent\hangindent=2em\hangafter=1 - Consider temporal ordering of frames (earlier frames come first).
\par\noindent\hangindent=2em\hangafter=1 - Pay attention to camera motion, object motion, and spatial layout.
\par\noindent\hangindent=2em\hangafter=1 - If frames show a video sequence, reason about how objects and the scene change over time.
\end{minipage}}
\end{minipage}\par\vspace{8pt}

\section{\benchname Benchmark}
\label{sec:suppl_bench}
\subsection{Overview}
\label{sec:suppl_bench_overview}

3D question answering benchmarks evaluate where objects are and how their spatial relationships depend on the viewpoint~\cite{yang2024think, yang2025mmsi, wang2025mindcube}, and recent 4D benchmarks add camera and object motion~\cite{zhou2025vlm4d, zhang2025dsibenchbenchmarkdynamicspatial, wu2026indoor}, relationships that change over time~\cite{trace4d2026, Zhou_2026_CVPR}, and multiple videos~\cite{lin2025mmsivideobenchholisticbenchmarkvideobased}.
\benchname is designed so that a question is answered from the geometry of the scene rather than from priors learned from videos.
Its questions ask about the scene along the spatial and the temporal axes, and they require the motion of the camera to be disentangled from the motion of the objects.
They fall into three groups.

\paragrapht{Camera and object motion disentanglement.}
When an object shifts in the frame or changes in apparent size, the cause may be the camera, the object, or both.
The questions ask which of them moves and which motion explains the change, so that the two motions have to be estimated jointly.

\paragrapht{Trajectory perception.}
The questions ask for the shape of the path of an object on the ground as seen from above.
This path differs from the path traced in the image whenever the camera moves or the object moves in depth.

\paragrapht{Novel-view reasoning.}
The model receives the video and a single image from a camera that is not in the video, and is asked how the objects are arranged and how they occlude one another from that fixed viewpoint over time.
The answer cannot be observed in any input frame.

\subsection{Construction Details}
\label{sec:suppl_bench_construction}

\paragrapht{Video data collection.}
We use existing videos for motion disentanglement and trajectory perception, and generate synthetic videos for novel-view reasoning. We collect Koala-36M~\cite{wang2025koala} clips used in DSR-Bench~\cite{Zhou_2026_CVPR}, Waymo~\cite{sun2020scalability} clips used in STI-Bench~\cite{li2025sti}, and clips from SA-V~\cite{ravi2025sam}, TotalRecon~\cite{song2023total}, Point Odyssey~\cite{zheng2023pointodyssey}, and Dynamic Replica~\cite{karaev2023dynamicstereo} used in Dyn-Bench~\cite{huang2026thinking}. For trajectory perception, we also use BEDLAM2.0~\cite{tesch2026bedlam2}, which provides synthetic human videos and ground-truth trajectories. Using CLEVRER~\cite{yi2019clevrer} as a reference, we render videos of moving colored shapes, such as spheres, cubes, and cylinders, in Blender. Each scene uses predefined object trajectories, a moving source camera, and a fixed novel-view camera. The benchmark contains 363 unique scenes (Table~\ref{tab:suppl_bench_video_source}).

\paragrapht{QA generation.}
For real videos, Point Odyssey, and Dynamic Replica, we estimate depth and camera poses with VGGT-$\Omega$~\cite{Wang_2026_CVPR}, detect objects with Grounding DINO~\cite{liu2024grounding}, and track their masks with SAM3~\cite{carion2026sam}. We then lift the masked depth into 3D to extract object trajectories. For BEDLAM2.0 and our Blender-rendered scenes, we use ground-truth trajectories. From these trajectories and the associated geometry, we generate questions with the templates in Table~\ref{tab:suppl_bench_template} and determine their answers with the rule-based criteria in Table~\ref{tab:suppl_bench_criteria}. The questions and answers of the existing videos undergo human review.

\subsection{Examples and Qualitative Comparison}
\label{sec:suppl_bench_examples}
\begin{figure*}[p]
    \centering
    \includegraphics[
        width=\linewidth
        ]{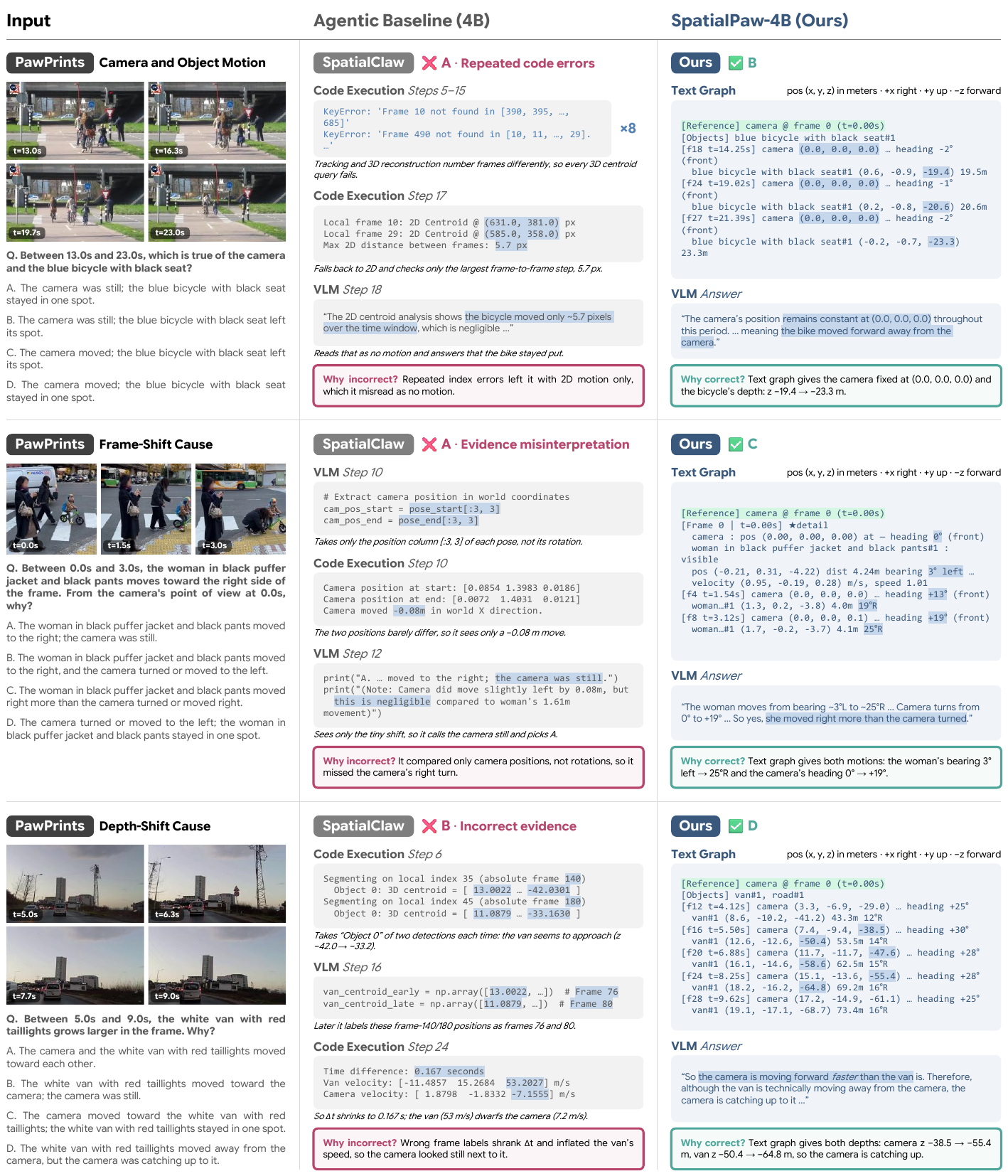}
    \caption{
        \textbf{Qualitative examples of \method{} and other agentic baselines on \benchname.}
    }
    \label{fig:suppl_ours_qual_1}
\end{figure*}

\begin{figure*}[p]
    \centering
    \includegraphics[
        width=\linewidth
        ]{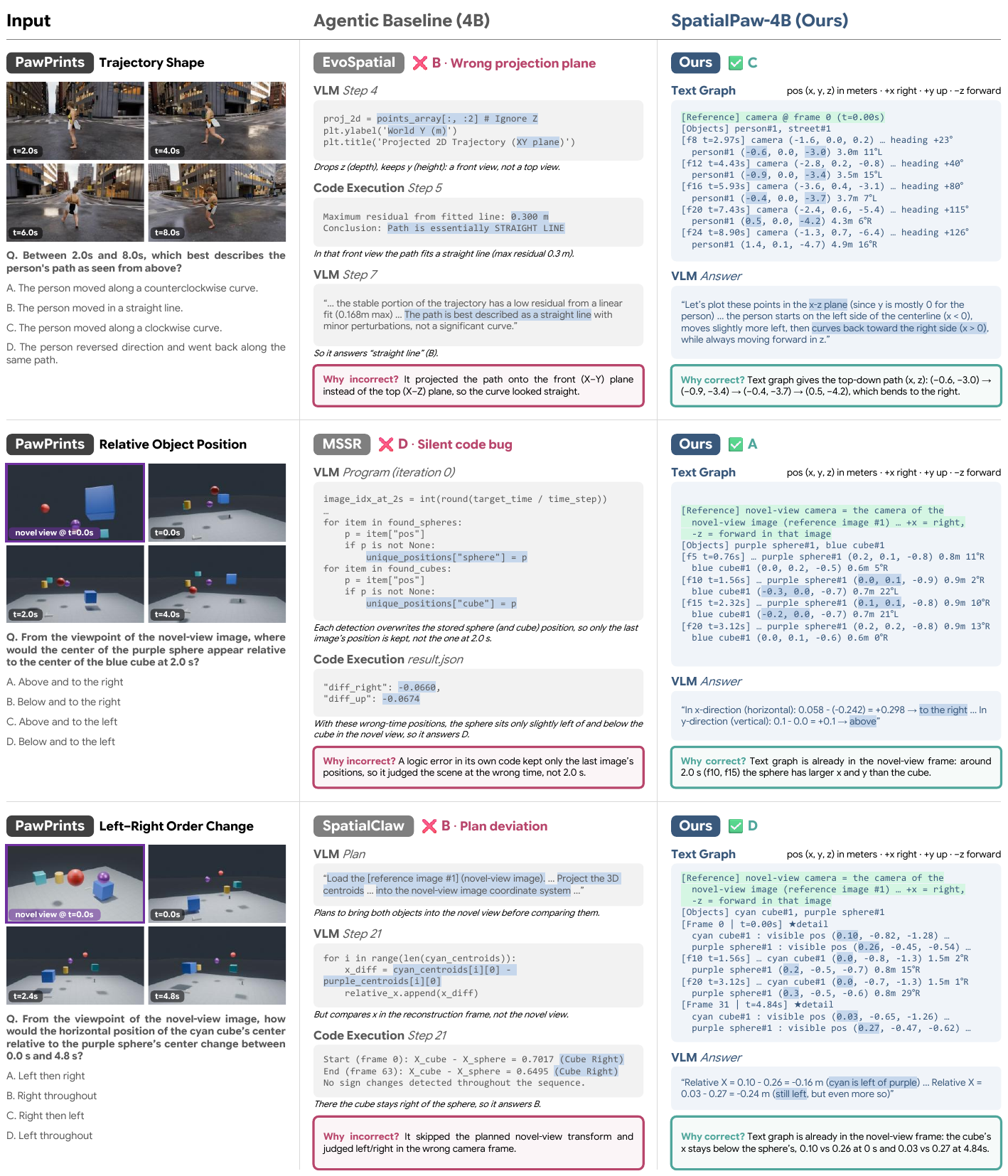}
    \caption{
        \textbf{Qualitative examples of \method{} and other agentic baselines on \benchname.}
    }
    \label{fig:suppl_ours_qual_2}
\end{figure*}

\begin{figure*}[p]
    \centering
    \includegraphics[
        width=\linewidth
        ]{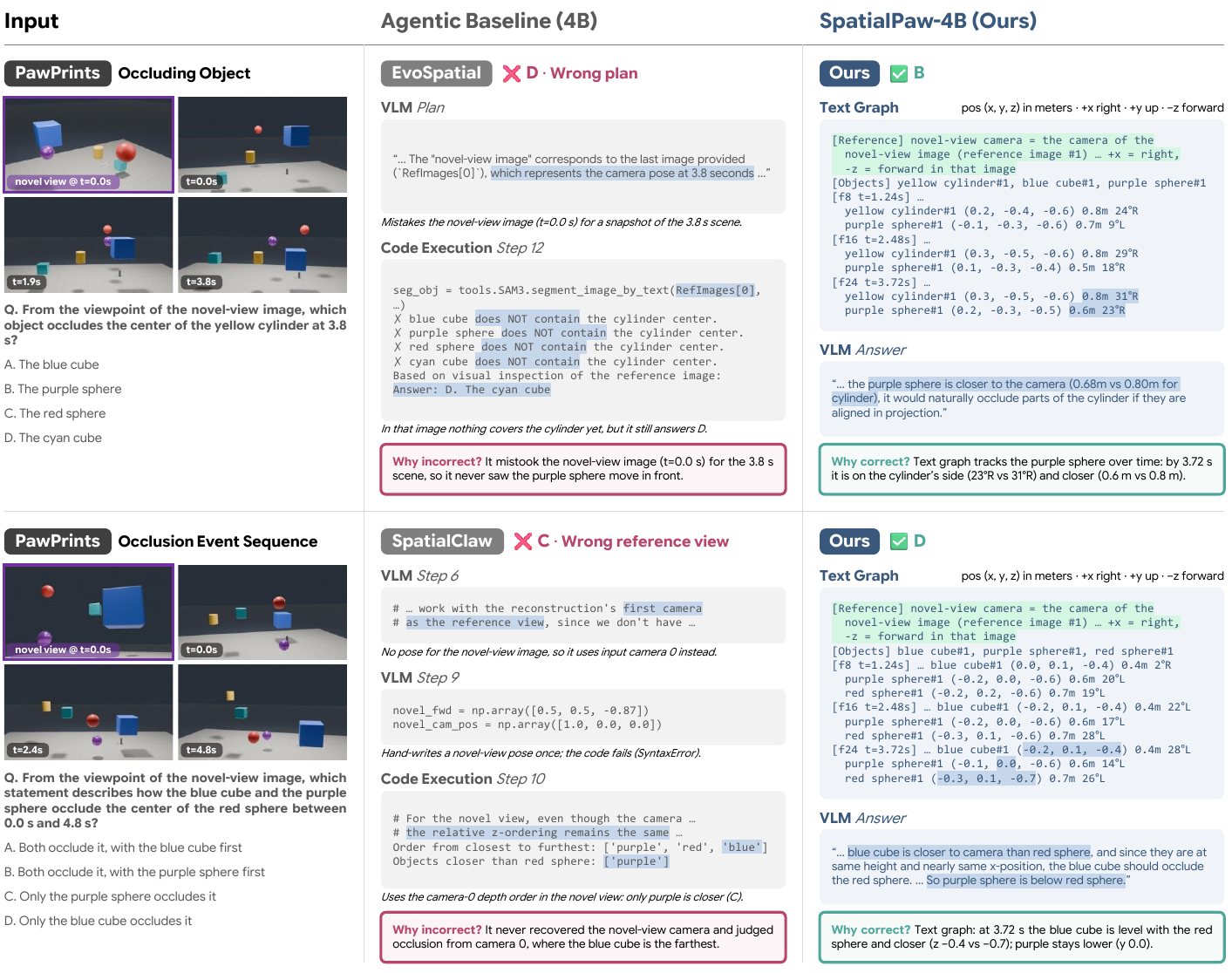}
    \caption{
        \textbf{Qualitative examples of \method{} and other agentic baselines on \benchname.}
    }
    \label{fig:suppl_ours_qual_3}
\end{figure*}

\benchname contains 560 four-option questions across 363 scenes and eight question types.
Figures~\ref{fig:suppl_ours_qual_1}--\ref{fig:suppl_ours_qual_3} show example questions from \benchname with the answers of \method and other agentic baselines.
Table~\ref{tab:suppl_pawprints_all} evaluates additional agents on \benchname. The other agents~\cite{gong2026sagent20spatialreasoning, yu2026evospatialexperiencedrivenskilltool, guo2026pursuing} use Qwen3.5-4B, except DynThinker, which uses Qwen3-VL-8B~\cite{bai2025qwen3vltechnicalreport}, and \method is shown with Qwen3.5-4B and Qwen3.5-9B.
\begin{table}[!ht]  %
\centering
\caption{
\textbf{Video sources and scene counts.}
M: camera and object motion disentanglement;
T: trajectory perception;
N: novel-view reasoning.
}
\label{tab:suppl_bench_video_source}
\small
\setlength{\tabcolsep}{0pt}
\begin{tabular*}{\columnwidth}
{@{\extracolsep{\fill}}lcr@{}}
\toprule
\textbf{Video source} & \textbf{QA categories} & \textbf{Scenes} \\
\midrule
\multicolumn{3}{l}{\textit{Real videos}} \\
Koala-36M       & M, T & 103 \\
SA-V            & M, T & 75  \\
Waymo           & M, T & 32  \\
TotalRecon      & M, T & 9   \\
\midrule
\multicolumn{3}{l}{\textit{Provided synthetic videos}} \\
Point Odyssey   & M    & 1   \\
Dynamic Replica & M    & 1   \\
BEDLAM2.0       & T    & 40  \\
\midrule
\multicolumn{3}{l}{\textit{Generated synthetic videos}} \\
Blender-rendered scenes & N & 102 \\
\midrule
\textbf{Total} & & \textbf{363} \\
\bottomrule
\end{tabular*}
\end{table}  %
\providecommand{\pawhdshift}{-0.5\dimexpr\aboverulesep+\belowrulesep+\cmidrulewidth\relax}
\begin{table}[!ht]
\centering
\caption{
\textbf{Additional agents on \benchname.}
Accuracy (\%) by question type.
}
\label{tab:suppl_pawprints_all}
\resizebox{\linewidth}{!}{
\begin{tabular}{c lc cccc cc}
\toprule
& & & & & & & \multicolumn{2}{c}{\textbf{Ours}} \\
\cmidrule(l){8-9}
& Question Type & $n$ & DynThinker & S-Agent2 & EvoSpatial & MSSR & 4B & 9B \\
\midrule
\multirow{6}{*}{\rotatebox[origin=c]{90}{Video-based}}
& \multicolumn{8}{l}{\textit{Camera and object motion disentanglement}} \\
& Camera and Object Motion & 84  & 41.7 & \tthird 60.7 & 45.2 & 16.7 & \tsecond 67.9 & \tfirst 70.2 \\
& Frame-Shift Cause        & 120 & 29.2 & 43.3 & \tthird 44.2 & 20.0 & \tsecond 55.8 & \tfirst 62.5 \\
& Depth-Shift Cause        & 94  & 27.7 & \tsecond 59.6 & 46.8 & 36.2 & \tthird 57.4 & \tfirst 67.0 \\
\cmidrule(l){2-9}
& \multicolumn{8}{l}{\textit{Trajectory perception}} \\
& Trajectory Shape         & 62  & 19.4 & \tthird 24.2 & 22.6 & 19.4 & \tfirst 41.9 & \tsecond 38.7 \\
\midrule
\multirow{5}{*}{\rotatebox[origin=c]{90}{Novel-view}}
& \multicolumn{8}{l}{\textit{Novel-view reasoning}} \\
& Left--Right Order Change & 50  & \tthird 34.0 & 26.0 & 16.0 & 12.0 & \tfirst 58.0 & \tsecond 54.0 \\
& Occlusion Event Sequence & 50  & \tsecond 24.0 & \tfirst 28.0 & \tsecond 24.0 & \tthird 8.0 & \tsecond 24.0 & \tsecond 24.0 \\
& Occluding Object         & 50  & \tthird 28.0 & 10.0 & 26.0 & 12.0 & \tsecond 30.0 & \tfirst 32.0 \\
& Relative Object Position & 50  & \tthird 22.0 & 18.0 & 10.0 & 10.0 & \tsecond 24.0 & \tfirst 40.0 \\
\midrule
& \textit{All video-based} & 360 & 30.0 & \tthird 48.3 & 41.4 & 23.3 & \tsecond 56.7 & \tfirst 61.4 \\
& \textit{All novel-view}  & 200 & \tthird 27.0 & 20.5 & 19.0 & 10.5 & \tsecond 34.0 & \tfirst 37.5 \\
\cmidrule(l){2-9}
& \textbf{All}             & 560 & 28.9 & \tthird 38.4 & 33.4 & 18.8 & \tsecond 48.6 & \tfirst 52.9 \\
\bottomrule
\end{tabular}}
\end{table}
\begin{table*}[t]
\centering
\caption{
\textbf{Question templates and example choices.}
[Interval] denotes ``Between \{t1\} s and \{t2\} s,''
and [View] denotes ``From the viewpoint of the novel-view image.''
One of four answer options is shown for each question.
}
\label{tab:suppl_bench_template}
\footnotesize
\setlength{\tabcolsep}{4pt}
\renewcommand{\arraystretch}{0.93}  %
\def\vblk#1{$\vcenter{\hbox{#1}}$}%
\def\tplW{\dimexpr\textwidth-1.2em-8pt\relax}%
\def\tplA{\dimexpr(\textwidth-1.2em-24pt)*18/100\relax}%
\def\tplB{\dimexpr(\textwidth-1.2em-24pt)*49/100\relax}%
\def\tplC{\dimexpr(\textwidth-1.2em-24pt)*33/100\relax}%
\begin{tabular}{@{}>{\centering\arraybackslash}p{1.2em}p{\tplW}@{}}
\toprule
 &
\vblk{\begin{tabular}{@{}p{\tplA}p{\tplB}p{\tplC}@{}}
\raggedright \textbf{Question type} &
\raggedright \textbf{Question template} &
\raggedright \textbf{Example choice} \tabularnewline
\end{tabular}} \\
\midrule

\vblk{\rotatebox{90}{Video-based}} &
\vblk{\begin{tabular}{@{}p{\tplA}p{\tplB}p{\tplC}@{}}
\multicolumn{3}{@{}l}{\textit{Camera and object motion disentanglement}} \\
\raggedright \textbf{Camera and object motion} &
\raggedright [Interval] which is true of the camera and \{object\}? &
\raggedright The camera moved; \{object\} left its spot.
\tabularnewline
\cmidrule{1-3}
\raggedright \textbf{Frame-shift cause} &
\raggedright [Interval] \{object\} moves toward the left side of the frame.
From the camera's point of view at \{t1\} s, why? &
\raggedright The camera turned or moved right more than \{object\} moved right.
\tabularnewline
\cmidrule{1-3}
\raggedright \textbf{Depth-shift cause} &
\raggedright [Interval] \{object\} grows larger in the frame. Why? &
\raggedright \{object\} moved away from the camera, but the camera was catching up to it.
\tabularnewline
\cmidrule{1-3}
\multicolumn{3}{@{}l}{\textit{Trajectory perception}} \\
\raggedright \textbf{Trajectory shape} &
\raggedright [Interval] which best describes \{object\}'s path as seen from above? &
\raggedright \{object\} reversed direction and went back along the same path.
\tabularnewline
\end{tabular}} \\
\midrule

\vblk{\rotatebox{90}{Novel-view}} &
\vblk{\begin{tabular}{@{}p{\tplA}p{\tplB}p{\tplC}@{}}
\multicolumn{3}{@{}l}{\textit{Novel-view reasoning}} \\
\raggedright \textbf{Relative object position} &
\raggedright [View] where would the center of \{A\} appear relative to the center of \{B\} at \{t\} s? &
\raggedright Above and to the left
\tabularnewline
\cmidrule{1-3}
\raggedright \textbf{Left--right order change} &
\raggedright [View] how would the horizontal position of \{A\}'s center relative to \{B\}'s center change between \{t1\} s and \{t2\} s? &
\raggedright Left then right
\tabularnewline
\cmidrule{1-3}
\raggedright \textbf{Occluding object} &
\raggedright [View] which object occludes the center of \{target\} at \{t\} s? &
\raggedright The blue cube
\tabularnewline
\cmidrule{1-3}
\raggedright \textbf{Occlusion event sequence} &
\raggedright [View] which statement describes how \{A\} and \{B\} occlude the center of \{target\} between \{t1\} s and \{t2\} s? &
\raggedright Both occlude it, with \{A\} first.
\tabularnewline
\end{tabular}} \\
\bottomrule
\end{tabular}
\end{table*}

\begin{table*}[t]
\centering
\caption{
\textbf{Main criteria for determining the answers.}
Motion and trajectory criteria use estimated geometry for real videos and ground-truth trajectories for BEDLAM2.0;
novel-view criteria use the renderer's ground truth for the novel-view camera over the whole video.
$d$ denotes the camera--object distance, and the median depth is taken over all frames of the video.
}
\label{tab:suppl_bench_criteria}
\footnotesize
\setlength{\tabcolsep}{4pt}
\renewcommand{\arraystretch}{0.93}  %
\def\vblk#1{$\vcenter{\hbox{#1}}$}
\def\crW{\dimexpr\textwidth-1.2em-8pt\relax}
\dimen0=0pt\def\crM#1{\setbox0\hbox{#1}\ifdim\wd0>\dimen0 \dimen0=\wd0\fi}
\crM{\textbf{Camera and object motion}}
\crM{\textbf{Occlusion event sequence}}
\crM{\textbf{Relative object position}}
\crM{\textbf{Left--right order change}}
\edef\crA{\the\dimen0}
\def\crB{\dimexpr\textwidth-1.2em-16pt-\crA\relax}
\begin{tabular}{@{}>{\centering\arraybackslash}p{1.2em}p{\crW}@{}}
\toprule
 &
\vblk{\begin{tabular}{@{}p{\crA}p{\crB}@{}}
\raggedright \textbf{Question type} &
\raggedright \textbf{How the answer is determined} \tabularnewline
\end{tabular}} \\
\midrule

\vblk{\rotatebox{90}{Video-based}} &
\vblk{\begin{tabular}{@{}p{\crA}p{\crB}@{}}
\multicolumn{2}{@{}l}{\textit{Camera and object motion disentanglement}} \\
\raggedright \textbf{Camera and object motion} &
\raggedright Each option combines one camera state and one object state. \newline
\textbf{Camera moved:} turns $\ge 2^\circ$/s on average, or travels $\ge 0.10$ of the median depth. \newline
\textbf{Camera was still:} turns $\le 0.5^\circ$/s and travels $\le 0.025$ of the median depth. \newline
\textbf{Object left its spot:} its center gets $\ge 0.15\,d$ and $\ge$ one object size away from its start position. \newline
\textbf{Object stayed in one spot:} its center stays within $0.03\,d$ and 0.3 object sizes of its start position.
\tabularnewline
\cmidrule{1-2}
\raggedright \textbf{Frame-shift cause} &
\raggedright The object's shift in the frame, measured as its left--right angle from the camera's forward direction, is split into the part caused by the camera and the part caused by the object. \newline
\textbf{Only the camera / object moved:} one part $\ge 6^\circ$, the other $\le 2^\circ$. \newline
\textbf{Both moved:} both parts $\ge 6^\circ$, pushing the object toward the same side. \newline
\textbf{Camera / object moved more:} both moved the same way, so the two parts ($\ge 6^\circ$ each) push the object toward opposite sides; the larger push exceeds the smaller by $\ge 6^\circ$.
\tabularnewline
\cmidrule{1-2}
\raggedright \textbf{Depth-shift cause} &
\raggedright The change in camera--object distance is split into how much the camera and the object each closed or opened the gap, as a fraction of the starting distance. \newline
\textbf{Only the camera / object moved:} one closes or opens the gap by $\ge 15\%$ of the starting distance, the other by $\le 5\%$. \newline
\textbf{Both moved toward or away from each other:} each closes, or each opens, the gap by $\ge 15\%$. \newline
\textbf{Camera / object was catching up or pulling away:} both move the same way by $\ge 15\%$; the faster one decides whether the gap closes or opens, and the gap changes by $\ge 13\%$ overall.
\tabularnewline
\cmidrule{1-2}
\multicolumn{2}{@{}l}{\textit{Trajectory perception}} \\
\raggedright \textbf{Trajectory shape} &
\raggedright \textbf{Clockwise / counterclockwise curve:} seen from above, the direction of travel changes by $45^\circ$--$135^\circ$ to the right / left between the first and last thirds of the path. \newline
\textbf{Reversed and went back:} the object turns around by $\ge 150^\circ$ and returns along nearly the same path, within 0.6 object sizes of it.
\tabularnewline
\end{tabular}} \\
\midrule

\vblk{\rotatebox{90}{Novel-view}} &
\vblk{\begin{tabular}{@{}p{\crA}p{\crB}@{}}
\multicolumn{2}{@{}l}{\textit{Novel-view reasoning}} \\
\raggedright \textbf{Relative object position} &
\raggedright \textbf{Above / below, left / right:} A's center is clearly above or below and left or right of B's center, from 0.2\,s before to 0.2\,s after the queried time.
\tabularnewline
\cmidrule{1-2}
\raggedright \textbf{Left--right order change} &
\raggedright \textbf{Left / right throughout:} A's center stays on one side of B's center for the whole interval. \newline
\textbf{Left then right / right then left:} A's center passes B's center once, staying on each side for $\ge 1.2$\,s.
\tabularnewline
\cmidrule{1-2}
\raggedright \textbf{Occluding object} &
\raggedright \textbf{Occluder:} the object in front of the target's center, as seen from the novel-view camera, from 0.2\,s before to 0.2\,s after the queried time.
\tabularnewline
\cmidrule{1-2}
\raggedright \textbf{Occlusion event sequence} &
\raggedright \textbf{Only A / only B occludes it:} only one of A and B hides the target's center, once, for at least 0.4\,s. \newline
\textbf{Both occlude it, with A / B first:} A and B each hide it once for at least 0.4\,s, at least 0.8\,s apart.
\tabularnewline
\end{tabular}} \\
\bottomrule
\end{tabular}
\end{table*}

\section{Limitations and Broader Impact}
\label{sec:suppl_limitations}
\paragrapht{Limitations.}  %
\label{sec:suppl_g_limitations}
A possible bottleneck of \method is the quality of the perception models that it composes.
The text graph states the geometry predicted by the reconstruction and tracking models as given, so errors in this geometry may carry over to the answer in some cases.
Stronger reconstruction, segmentation, and vision-language models could reduce such cases, and since \method uses these models without training, they can replace the current ones directly.

\paragrapht{Broader Impact.}
\label{sec:suppl_g_impact}
\method is training-free and adds no parameters to the backbone vision-language model, so existing models gain spatial reasoning ability without any additional training data or fine-tuning.
It calls the model only for a short selection and for the answer, which keeps latency low and makes small vision-language models reliable spatial reasoners that run locally.
This directly benefits embodied applications such as wearable assistants and mobile robots, which operate under tight memory, compute, and power budgets and for which repeatedly querying a large remote model is slow and costly.
\end{document}